\pdfoutput=1  

\documentclass[10pt,twocolumn,letterpaper]{article}

\usepackage[ieeeauthors]{cvpr}

\usepackage{algorithm}
\usepackage{algpseudocode}

\usepackage{cuted} 

\usepackage{currfile} 

\usepackage{caption} 

\definecolor{cvprblue}{rgb}{0.21,0.49,0.74}
\usepackage[breaklinks,colorlinks,allcolors=cvprblue,bookmarks=true]{hyperref}
\hypersetup{
  pdftitle={Beyond Detection: Unified Memory-Guided Forensics for Localising, Attributing, and Discovering Audio-Visual Forgeries},
  pdfauthor={Tharindu Fernando, Clinton Fookes, Sridha Sridharan},
  pdfkeywords={deepfake detection, audio-visual forensics, forgery localisation, attribution}
}

\title{Beyond Detection: Unified Memory-Guided Forensics for Localising,\\
Attributing, and Discovering Audio-Visual Forgeries}

\author{%
Tharindu~Fernando,~\IEEEmembership{Member,~IEEE,} and
Clinton~Fookes,~\IEEEmembership{Senior~Member,~IEEE}
\IEEEcompsocitemizethanks{%
  \IEEEcompsocthanksitem T. Fernando and C. Fookes are with the
  Signal Processing, Artificial Intelligence and Vision Technologies (SAIVT)
  research program, Queensland University of Technology, Brisbane, Australia.
}%
}

\begin{document}
\maketitle

\begin{strip}
\centering
\includegraphics[width=\linewidth]{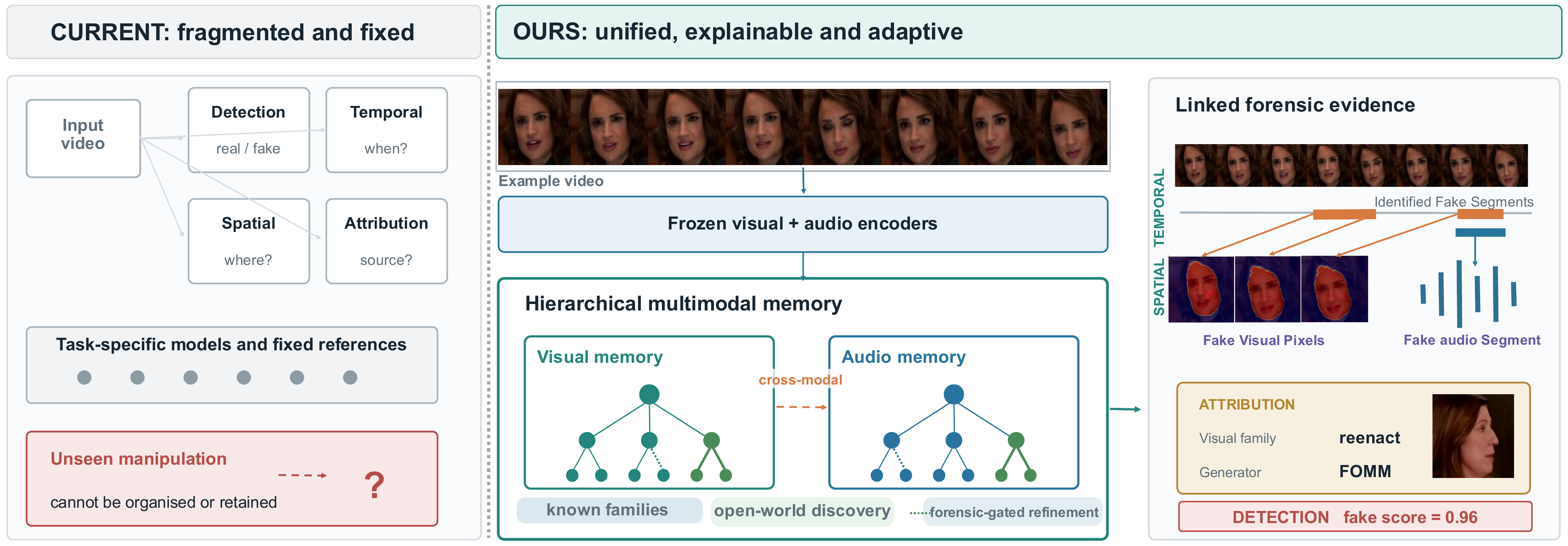}
\captionsetup{hypcap=false}
\captionof{figure}{Overview of conventional and proposed multimodal forensics. Conventional methods use fixed, task-specific knowledge, whereas our hierarchical audio-visual memory links detection, spatio-temporal localisation, and attribution through forensic-aware refinement and open-world discovery.}
\captionsetup{hypcap=true}
\label{fig:\currfilebase}%
\end{strip}
\newcommand{\bench}{FOCAL\xspace} 
\begin{abstract}

Audio-visual forgery detectors increasingly achieve high detection accuracy, but forensic analysis requires more than deciding whether a video is manipulated: it requires localising the evidence in space and time, attributing it to a source when possible, and recognising when that evidence does not match known manipulations. We address these tasks through a unified memory-guided architecture with evolving manipulation-family evidence for localisation and discovery, and stable source-specific evidence for attribution. Forensic-consistency gating evolves known-family evidence using representation compatibility, localisation reliability, and cross-modal consistency, while label-free discovery expands the taxonomy for unexplained deployment evidence. We also introduce \bench{}, a controlled benchmark spanning face-region, off-face, and narrative-audio manipulations with matched controls. Across LAV-DF, AV-Deepfake1M, and DDL, our method improves temporal localisation, with particularly large gains at strict temporal IoU: AP@0.95 reaches 69.21 versus 45.84 on LAV-DF and 38.95 versus 12.13 on AV-Deepfake1M. On \bench{}, the margin over the strongest baseline increases as the manipulated evidence moves away from conventional face and voice priors. Existing baselines do not jointly provide generator attribution and open-world forensic discovery; our frozen attribution bank achieves 90.8\% generator attribution accuracy, while unseen generators are routed to their correct family at 96.5--97.8\% and a fully held-out manipulation family is recovered with an OSCR of 0.75 or above. 
\end{abstract}


\section{Introduction}
\label{sec:intro}

Digital media manipulation is rarely an all-or-nothing event. A face may be altered for only a few seconds of a video, a voice may be cloned for a short phrase, or authentic visual and audio elements may be selectively recombined to change the meaning of an event. In practice, forensic analysts are rarely interested in a single real or fake decision. They seek to determine whether manipulation occurred, where it appears within a frame, when it occurs in a sequence, and what type of manipulation produced it. Equally important is the evidence supporting that conclusion. A system that identifies a forged video but cannot localise the manipulated region, specify the temporal extent of the edit, or explain the basis of its decision provides only limited forensic value. Addressing modern media forensics therefore requires detection, spatial localisation, temporal localisation, and attribution to be treated as parts of a unified problem rather than as independent tasks.

Despite significant progress in each of these areas, current approaches remain fragmented (Figure 1 left). Most methods are designed for a single objective, such as manipulation detection, temporal localisation, or source attribution, and consequently learn task-specific representations that offer little support for the others. As a result, forensic evidence is often scattered across multiple models with no common mechanism linking forensic decisions to their underlying evidence. Existing benchmarks reinforce this separation. Most provide file-level labels, coarse manipulated-region annotations, or isolated manipulation categories \cite{cai2022you, cai2024av, miao2025ddl}. More importantly, they provide limited insight into what a detector has actually learned. Strong performance may arise from manipulation artefacts, compression traces, generator-specific signatures, or unintended dataset shortcuts, yet existing evaluations offer little ability to distinguish between them. This lack of identifiability makes it difficult to develop or assess forensic systems that are both unified and interpretable.

In this work, we address these challenges through the joint design of a forensic framework and benchmark. We introduce a forensic-aware evolving memory architecture that drives detection and temporal localisation, while its retrieved evidence conditions spatial localisation and source attribution within a common frozen audio--visual feature space (Figure 1 right). We further introduce a fine-grained multimodal benchmark containing diverse visual and audio manipulations, dense spatial and temporal annotations, and matched control conditions designed to make detector behaviour identifiable. The benchmark exposes limitations of existing forensic representations that the framework is designed to address.

Our design is motivated by several empirical observations and design principles. Forensic evidence should not be uniformly invariant or uniformly adaptive: localisation requires manipulation evidence that generalises yet evolves with forensic observations, discovery requires the taxonomy itself to evolve, whereas attribution requires source-specific evidence that remains stable. We further hypothesise that audio and visual manipulations are uniquely structured and require modality-specific hierarchies. We therefore represent manipulations through interacting audio and visual memory hierarchies that evolve independently but exchange information across modalities. We further find that unrestricted memory updates cause prototypes to drift from their manipulation families, degrading the forensic evidence used for localisation, while a fixed taxonomy cannot represent manipulation families absent during training. These observations motivate complementary localisation and attribution representations, forensic-aware memory update policies, and adaptive open-world discovery. 
Our contribution lies in how forensic evidence is organised and allowed to evolve: within known manipulation families, evidence evolves through a forensic-consistency gate coupling representation compatibility, localisation reliability, and cross-modal consistency, while source-specific references remain fixed for attribution. At deployment, adaptation shifts from evidence evolution to taxonomy evolution, allowing unfamiliar forensic evidence to form new manipulation families without altering validated known-family anchors.

Our contributions are threefold:

\begin{enumerate}
    \item We introduce a unified memory-guided framework for multimodal media forensics that supports manipulation detection, spatial and temporal localisation, and attribution as linked outputs, with retrieved memory evidence conditioning spatial localisation and source attribution. 

    \item We present a fine-grained multimodal benchmark containing diverse visual and audio manipulations, dense spatial and temporal annotations, and matched control conditions that enable identifiable evaluation of forensic behaviour.


    \item We introduce adaptive open-world forensic discovery, where unseen manipulation evidence is either associated with the known taxonomy or used to form new families online, while validated known-family anchors remain fixed.

\end{enumerate}

\section{Related Work}
\label{sec:related}


\noindent\textbf{Deepfake detection and localisation.} Deepfake analysis has progressed from binary detection~\cite{rossler2019faceforensics++} towards temporal and spatial localisation. BA-TFD+~\cite{cai2023glitch} and UMMAFormer~\cite{zhang2023ummaformer} localise manipulated temporal segments using audio--visual evidence, while TruFor~\cite{guillaro2023trufor} and DeCLIP~\cite{smeu2025declip} provide spatial evidence of manipulation. More recent methods consider explainable multimodal forensics, weakly supervised localisation, and source attribution~\cite{feng2026explainable,jia2022model,xu2025multimodal}, while omniFD~\cite{liu2025omnifd} jointly addresses detection and spatio-temporal localisation through multi-task learning. Nevertheless, localisation, attribution, and adaptation to previously unseen manipulations remain largely separate capabilities. Our goal is instead to link detection, spatial and temporal localisation, attribution, and open-set discovery through a common memory-guided forensic architecture. 

\noindent\textbf{Memory, prototypes, and open-world forensics.} Memory and prototype methods provide complementary pieces of this problem. Neural memory has been used to improve deepfake generalisation~\cite{fernando2020detection}, while prototype-based methods support interpretable detection and localisation~\cite{trinh2021interpretable,khalid2024explanet}. Separate work uses exemplar or centroid banks for generator attribution and unknown-source rejection~\cite{fang2023open,abady2024siamese}, and continual or incremental approaches expand prototype representations as new forgery domains are introduced~\cite{cheng2025stacking,liu2025growing,tian2024dynamic}. Recent open-world attribution methods further enable progressive discovery of previously unseen generators~\cite{infantino2026face,qin2026increfa}. These advances establish memory-based generalisation, interpretable prototypes, source attribution, and incremental discovery, but in separate systems. We combine these capabilities through modality-specific hierarchical memories that support localisation and open-world discovery, coupled with a separate frozen representation that preserves generator-specific evidence for attribution. A more comprehensive discussion of related work is provided in the supplementary material.

\section{Method}
\label{sec:method}

\subsection{Problem Formulation and Overview}
\label{subsec:formulation}

\noindent\textbf{Task.} Given a clip with per-frame features from one or more modalities $m\in\mathcal{M}=\{\mathrm{visual},\mathrm{audio}\}$, let $X^m\in\mathbb{R}^{T\times d_m}$ denote the frozen-encoder features for modality $m$ over $T$ time steps. We seek four linked forensic outputs: an authenticity decision, temporal localisation of manipulated segments, spatial localisation of manipulated regions, and source attribution. Visual frames are encoded by a frozen CLIP ViT-L/14 (768-d)~\cite{radford2021learning} and audio by a frozen Wav2Vec2 XLS-R-300M (1024-d)~\cite{babu2021xls}; freezing both encoders provides a stable feature space that can be cached and reused across tasks. 

\noindent\textbf{Hierarchical forensic memory.} For each modality, we maintain a two-level prototype tree $\mathcal{T}^m$ whose parents represent manipulation families and whose children capture finer structure within each family. Prototypes are non-gradient buffers, while the projection, graph-refinement, and readout parameters are learned (Sec.~\ref{subsec:memory}). Querying a representation $z\in\mathbb{R}^{d_m}$ returns,
\begin{equation} (r,a)=\mathcal{R}(z;\mathcal{T}^m), \qquad r\in\mathbb{R}^{D}, \label{eq:read-signature} \end{equation} where $r$ is the memory readout used for detection and temporal localisation, and $a$ is a retrieval descriptor identifying the winning family and its similarity. Spatial localisation instead preserves the frozen visual embedding at patch resolution while conditioning it on the corresponding memory readout through a separate decoder (Sec.~\ref{subsec:heads}).

\noindent\textbf{Read, refine, and discover.} The memory operates in two regimes that share the same read operator $\mathcal{R}$ but differ in how its structure may change. During training, manipulation-type labels route evidence to known families, whose fixed child banks are updated through forensic-consistency-gated refinement (Sec.~\ref{subsec:memory}). At test time, all learned parameters and known parents $\mathcal{P}^m_{\mathrm{known}}$ are frozen. An unsupervised, causal write may instead allocate and refine discovered parents $\mathcal{P}^m_{\mathrm{disc}}$ when evidence is insufficiently similar to the known hierarchy (Sec.~\ref{subsec:openset}). Queries are read against $\mathcal{P}^m_{\mathrm{known}}\cup\mathcal{P}^m_{\mathrm{disc}}$, but test-time updates are restricted to $\mathcal{P}^m_{\mathrm{disc}}$. Thus, training refines evidence within a fixed known taxonomy, whereas deployment may expand the taxonomy itself.

\noindent\textbf{Complementary forensic readers.} The relational evidence hierarchy is deliberately not required to preserve every generator-specific distinction. Localisation benefits from representations that generalise across generators, whereas attribution requires generator-specific evidence that such invariance can suppress. We therefore retain a fixed per-modality bank of generator centroids and query it using memory-conditioned encoder evidence projected into a common attribution space (Sec.~\ref{subsec:attribution}). When both modalities are available, their independently retrieved memory readouts are coupled only after retrieval through lightweight cross-modal attention (Sec.~\ref{subsec:crossmodal}). This yields linked but distinct representations: adaptive manipulation-family evidence for localisation and open-world discovery, and fixed generator references for source attribution.

\subsection{The Prototype Memory} \label{subsec:memory} For each modality $m\in\mathcal{M}$, the memory is organised as a two-level tree $\mathcal{T}^m$; we drop the superscript within this section. The tree contains $C$ parent prototypes $\{p_c\}_{c=1}^{C}$, each associated with a fixed bank of $K$ child prototypes $\{q_{c,k}\}_{k=1}^{K}$. Parents represent manipulation families, while children capture finer-grained forensic evidence within each family. Prototypes are stored as non-gradient buffers, while the projection $\pi(\cdot)$, graph-refinement network, and readout are learned through gradient optimisation. During supervised training, prototype content may be refined but the number of children per known family remains fixed.

\noindent\textbf{Star-graph refinement.} Before a query is compared against the tree, each parent is refined jointly with its children so that the parent representation reflects the sub-types observed beneath it. For a parent $c$, we form a star graph on nodes $\mathcal{N}_c=\{p_c\}\cup\{q_{c,k}\}_{k=1}^{K}$, with edges connecting the parent to each child and self-loops. A lightweight residual gated graph network then refines the parent and child representations over $L$ layers. We denote the resulting prototypes by $\{\tilde{p}_c,\tilde{q}_{c,k}\}$. The full message-passing procedure is provided in Sec. \ref{sec:supp_star_graph} of the supplementary material.

\paragraph{Read.}
A query $z$ is projected, $\zeta=\pi(z)$, and scored against the refined parents by cosine similarity. The winning family and the maximum parent similarity are:
\begin{equation}
c^\star = \operatorname*{arg\,max}_{c:\,\text{valid}} \cos(\zeta,\tilde{p}_c),
\qquad
s^{\mathrm{p}}(z) = \max_{c:\,\text{valid}} \cos(\zeta,\tilde{p}_c),
\end{equation}
and the attribution descriptor $a=(c^\star,\,s^{\mathrm{p}}(z),\,c^{\dagger})$
records the winning family, the maximum parent similarity, and the runner-up
family $c^{\dagger}=\arg\max_{c\neq c^\star}\cos(\zeta,\tilde{p}_c)$. The
readout fuses the winning refined parent and child and projects to the shared embedding width,
\begin{equation}
\label{eq:readout}
r = W_{o}\,\rho\big([\,\tilde{p}_{c^\star};\,\tilde{q}_{c^\star,k^\star}\,]\big)\in\mathbb{R}^{D}.
\end{equation}

Together, these operations instantiate the read operator $\mathcal{R}$ of \eqref{eq:read-signature}: the parent similarity $s^{\mathrm{p}}(z)$ ranks manipulation families and also gates open-set discovery (Sec.~\ref{subsec:openset}), while child-level similarity identifies the evidence mode considered for refinement below.

\paragraph{Forensic-consistency-gated refinement.} At training time, the manipulation-type label routes a query $z$ to its known parent $c$, with authentic content routed to $c_{\mathrm{real}}$. Let $k^\star=\arg\max_k\cos(\pi(z),\tilde q_{c,k})$ denote its most compatible evidence mode. Rather than absorbing every observation with a fixed update rate, we regulate the write using evidence compatibility, localisation reliability, and cross-modal forensic consistency: 

\begin{equation} \label{eq:forensic-gate} \begin{aligned} g^m(z) &= \sigma\!\left( \frac{\cos(\pi(z^m),\tilde q^m_{c,k^\star})-\tau_r}{T_r} \right) \exp\!\left(-\frac{\ell_{\mathrm{loc}}^m(z)}{T_{\mathrm{loc}}}\right) \\[-2pt] &\quad\times \exp\!\left(-\frac{d_{\mathrm{cm}}(z)}{T_{\mathrm{cm}}}\right). \end{aligned} \end{equation}

Here, $\ell_{\mathrm{loc}}^m$ is the temporal localisation loss of modality $m$ against its own segment labels, and $d_{\mathrm{cm}}$ measures disagreement between paired audio and visual forensic evidence, with $d_{\mathrm{cm}}=0$ when only one modality is available. The selected evidence mode is updated by \begin{equation} \label{eq:gated-write} q_{c,k^\star}\leftarrow \operatorname{Norm}\!\left[ (1-\alpha g^m(z))q_{c,k^\star} +\alpha g^m(z)z \right], \end{equation} after which $p_c$ tracks the mean of its $K$ children as before. Thus, forensically consistent observations exert stronger influence while ambiguous evidence is prevented from substantially modifying the known-family representation; supervised refinement never creates or removes children.


\subsection{Open-World Family Discovery}
\label{subsec:openset}

The refinement of Sec.~\ref{subsec:memory} updates evidence within a fixed \emph{known} taxonomy but never changes its structure. At deployment, forgeries may instead arise from families absent from the training label set. We therefore use a separate unsupervised, causal discovery process that can introduce new families online while leaving the validated known-family representation untouched.

\paragraph{Frozen anchors, discovered parents.}
Discovery is realised through gradient-free allocation within a fixed embedding space. The trained
projection, graph-refinement, fusion, and readout are copied and frozen; a
parallel set of \emph{discovered} parents $\mathcal{P}^m_{\text{disc}}$ is
initialised empty and allowed to grow, while the trained parents
$\mathcal{P}^m_{\text{known}}$ remain immutable. Reading and writing operate on
the union $\mathcal{P}^m=\mathcal{P}^m_{\text{known}}\cup\mathcal{P}^m_{\text{disc}}$:
a query is scored against all parents jointly and the readout is taken from the
globally most similar one,
\begin{equation}
c^\star=\operatorname*{arg\,max}_{c\,\in\,\mathcal{P}^m}\cos(\zeta,\tilde p_c),
\qquad 
r=\begin{cases} r_{\text{disc}} & c^\star\in\mathcal{P}^m_{\text{disc}}\\ r_{\text{known}} & \text{otherwise,}\end{cases}
\end{equation}
where $r_{\text{known}}$ and $r_{\text{disc}}$ are the readouts (Eq.~\eqref{eq:readout})
produced by the winning known and discovered parent, respectively. Note that the known and discovered categories compete on equal footing at read time. The
write, by contrast, mutates only $\mathcal{P}^m_{\text{disc}}$; the trained
anchors are never updated at test time, which prevents online discovery
from disturbing validated representations.

\paragraph{Label-free decision.}
Discovery is driven by the localiser, not by labels. Given a clip, the localiser
predicts a per-frame fake mask; features are mean-pooled over the predicted-fake
frames to form a query $z$ (clips with no predicted-fake frames are skipped). We
compute its similarity to the nearest known and nearest discovered parent,



\begin{equation} 
\begin{split} 
s_{\text{kn}} &= \max_{c\in\mathcal{P}^m_{\text{known}}} \cos(\zeta,\tilde p_c),\\ s_{\text{dc}} &= \max_{c\in\mathcal{P}^m_{\text{disc}}} \cos(\zeta,\tilde p_c) \qquad (s_{\text{dc}}=-\infty \text{ if } \mathcal{P}^m_{\text{disc}}=\emptyset). 
\end{split}
\end{equation}

and apply a three-way rule with thresholds $\theta_{\text{kn}}$ and
$\theta_{\text{dc}}$:
\begin{equation} \label{eq:openset-rule} \begin{cases} \text{assign to known } c & s_{\text{kn}}\ge\theta_{\text{kn}}\\[2pt] \text{absorb into discovered } c & s_{\text{kn}}<\theta_{\text{kn}}\wedge s_{\text{dc}}\ge\theta_{\text{dc}}\\[2pt] \text{spawn discovered parent} & \text{otherwise.} \end{cases} \end{equation}
The first branch leaves the memory unchanged for a confidently known manipulation. The second absorbs the observation into the nearest discovered family using a gradient-free moving-average update, while the third instantiates a new discovered family seeded by $z$. A spawned parent and its initial child are both initialised from $z$, so the standard parent--child readout in Eq.~\eqref{eq:readout} applies immediately. This discovery update is intentionally separate from the supervised forensic-consistency gate, since neither type labels nor localisation targets are available at deployment.

\paragraph{Bounded discovery.}
Unbounded discovery would eventually fragment the resulting taxonomy into many small and redundant categories. To maintain a compact representation, the memory imposes a budget of at most $P_{\max}$ discovered parents. After each new-family allocation, if $|\mathcal{P}^m_{\text{disc}}|>P_{\max}$, the two most similar discovered parents are merged whenever their cosine similarity exceeds $\theta_{\text{mrg}}$; otherwise, the stalest discovered parent is evicted. This keeps the discovered taxonomy bounded while allowing closely related families to consolidate over time. The real family is never considered for merging or eviction. Discovery therefore remains a controlled, self-consolidating process rather than an ever-growing collection of categories.

Because discovery operates online and consults only the localiser's own predictions, the memory at any point reflects only clips observed so far; no ground-truth manipulation labels are available at test time. Recall of new families is therefore bounded by the localiser: discovery can only occur where a manipulation has first been flagged. We report both the granularity and correctness of the resulting discovered taxonomy in Sec.~\ref{subsec:attr-eval}.


\subsection{Source Attribution} \label{subsec:attribution} Localisation and attribution place different demands on a representation. Localisation benefits from evidence that generalises across generators, whereas attribution requires generator-specific structure. We therefore separate the adaptive localisation memory from a fixed bank of generator centroids. Attribution retains these stable references while querying them using memory-conditioned encoder evidence in a modality-specific projected space. \paragraph{Fixed centroid bank.} For each modality, fake-pooled encoder features are clustered per generator to obtain unit-normalised centroids $\{\mu_j^m\}$ with labels $\{\ell_j\}$. These centroids are stored as non-gradient buffers and are never updated thereafter. Unlike the localisation prototypes of Sec.~\ref{subsec:memory}, they therefore remain stable as the memory is refined or expanded. \paragraph{Retrieval.} For modality $m$, encoder features and the corresponding memory readouts are pooled over frames predicted as fake by the localiser and fused before projection,\begin{equation} \label{eq:attr-query} \begin{aligned} \bar z_{\mathrm a}^m &= F^m\!\left([\operatorname{pool}(X^m,\hat{\mathbf f}); \operatorname{pool}(r^m,\hat{\mathbf f})]\right),\\ z_{\mathrm a}^m &= P_{\mathrm a}^m(\bar z_{\mathrm a}^m), \qquad \bar{\mu}_j^m=P_{\mathrm a}^m(\mu_j^m). \end{aligned} \end{equation} where $F^m$ maps the concatenated evidence back to $d_m$ before the modality-specific projection $P_{\mathrm a}^m$, shared by the query and centroid references. The centroid buffers $\mu_j^m$ remain fixed; $P_{\mathrm a}^m$ is learned only from the corresponding localisation supervision, without generator labels. The resulting query is matched against the projected references by cosine similarity, \begin{equation} \label{eq:attr} \begin{aligned} s_\ell &= \max_{j:\,\ell_j=\ell} \cos(z_{\mathrm a}^m,\bar{\mu}_j^m),\\ P(\ell \mid z_{\mathrm a}^m) &= \frac{\exp(s_\ell/\tau_{\mathrm a})} {\sum_{\ell'}\exp(s_{\ell'}/\tau_{\mathrm a})}. \end{aligned} \end{equation} Maintaining multiple centroids per label captures intra-class variability while preserving the intended attribution granularity. Because the query uses only frames identified as manipulated, no ground-truth temporal mask is required at inference. Memory refinement can affect attribution through the retrieved evidence used to form $z_{\mathrm a}^m$, while the underlying generator references remain fixed. \paragraph{Open-set novelty.} The same fixed references provide a label-free novelty signal, \begin{equation} \label{eq:attr-novelty} \operatorname{nov}(z_{\mathrm a}^m) = 1-\max_j\cos(z_{\mathrm a}^m,\bar{\mu}_j^m)\in[0,2], \end{equation} which increases as a query moves away from all known attribution categories.

\subsection{Cross-Modal Coupling} \label{subsec:crossmodal} The modality memories are read independently, but evidence in one modality can change the interpretation of another. A cloned voice, for example, increases the likelihood that an accompanying face has also been manipulated rather than being entirely authentic. We therefore allow the modality readouts to exchange information before decoding. At each time step, the readouts $\{r^m\}_{m\in\mathcal{M}}$ are treated as a short sequence of modality tokens and mixed through a lightweight multi-head self-attention layer. Let $R\in\mathbb{R}^{|\mathcal{M}|\times D}$ denote the matrix of active modality readouts, augmented with learned modality embeddings $\Phi$. The mixed representations are obtained as, 

\begin{equation} 
\tilde R = \mathrm{LN}\big((R+\Phi) + \mathrm{MHSA}(R+\Phi)\big),
\end{equation} 

using a single multi-head self-attention block $\mathrm{MHSA}(\cdot)$ over the modality tokens, where queries, keys, and values are formed from the same set of modality-specific tokens. The resulting rows $\tilde r^m$ replace the original readouts. The coupling layer is applied only when at least two modalities are present. When a single modality is available, the readout passes through unchanged, ensuring that cross-modal evidence is never inferred where none exists. This is the only point at which otherwise independent modality memories interact. Its role is not to fuse the memories themselves, but to allow evidence retrieved in one modality to influence the interpretation of another. We quantify the contribution of this interaction in Sec.~\ref{subsec:ablation}.

\subsection{Localisation Heads and Decoding} \label{subsec:heads} 

The memory produces compact forensic representations, but localisation ultimately requires predictions at temporal and spatial resolutions finer than these representations retain. We therefore decode the readouts through task-specific temporal and spatial heads. \paragraph{Temporal head.} The (optionally cross-modal) sequence of per-frame readouts $\{\tilde r_t\}_{t=1}^{T}$ combined with the projected input query $\zeta_t$ conditions a boundary-aware temporal localiser inspired by UMMAFormer~\cite{zhang2023ummaformer}, with a separate head used for each available modality. A linear projection and learned positional encoding are followed by an $L_t$-layer transformer encoder and a lightweight dilated-convolution pyramid with dilation rates $1,2,4,8$ to provide multi-scale temporal context. Three linear heads then predict, for each frame, a fake logit ($y^{\text{f}}_t$) together with explicit start ($y^{\text{s}}_t$) and end ($y^{\text{e}}_t$) logits, 

\begin{equation}
\{\,y^{\text{f}}_t,\;y^{\text{s}}_t,\;y^{\text{e}}_t\,\}_{t=1}^{T}
  = \mathrm{Temporal}\big(\{[\,\tilde r_t \,;\, \zeta_t\,]\}_{t=1}^{T}\big),
\end{equation}

The frame logit is the primary localisation signal, while the start and end logits explicitly model temporal boundaries and are supervised against segment edges (Sec.~\ref{subsec:training}). 

\paragraph{Interval decoding.} Per-frame probabilities $\sigma(y^{\text{f}}_t)$ are thresholded at $\theta$, and contiguous above-threshold runs are merged into temporal segments. Each segment is assigned the peak probability within its extent and is subject to a minimum-duration constraint, \begin{equation} \mathcal{S} = \Big\{ (t_a,t_b,\max_{t\in[t_a,t_b]}\sigma(y^{\text{f}}_t)) : \sigma(y^{\text{f}}_t)\ge\theta \text{ on } [t_a,t_b] \Big\}. \end{equation} For AP/AR evaluation, candidate segments are formed from start/end logit peaks and ranked by mean frame probability without thresholding; the $\theta$-thresholded decoder is used where a binary decision is required (control FPR, attribution pooling, and discovery)

\paragraph{Spatial reader.} Spatial localisation follows the DeCLIP decoder design~\cite{smeu2025declip} while conditioning the frozen CLIP patch-token grid on the corresponding memory readout. The memory-conditioned patch representation is projected and decoded by a lightweight convolutional decoder into a per-pixel manipulation logit map, which is upsampled to frame resolution and thresholded to obtain a binary mask. The encoder and memory readout remain fixed, while the projection and decoder are optimised independently of the temporal localiser using frame-level mask supervision (Sec.~\ref{subsec:training}). Patch tokens preserve spatial detail, while the memory readout provides retrieved forensic context for localisation.

\subsection{Training} \label{subsec:training} 

The temporal and spatial localisation pathways are trained separately. The modality-specific attribution projections are learned from the corresponding localisation supervision: $P_{\mathrm a}^{v}$ from spatial masks and $P_{\mathrm a}^{a}$ from temporal manipulation masks. Encoder features, memory readouts, and generator-centroid buffers remain fixed during this projection learning, and no attribution loss or generator-label supervision is used. Full training objectives, optimisation settings, evidence-refinement schedules, and implementation details are provided in Sec.~\ref{sec:sup-training} of the supplementary material.

\section{The \bench{} Benchmark} \label{sec:dataset}

We introduce \bench{} (Fine-grained Off-face Controlled Audio-visual Localisation), a diagnostic benchmark designed to test not only where a detector localises manipulated evidence, but whether its prediction is specific to the manipulation of interest. Existing localisation benchmarks predominantly concentrate evidence in the face or speech signal, making it difficult to distinguish genuine forensic reasoning from reliance on face-, voice-, or processing-specific shortcuts. \bench{} addresses this by varying both the location and nature of the manipulated evidence and by pairing fabricated samples with matched controls. \bench{} spans three evaluation settings along an increasingly challenging evidence regime. The \textbf{face-region} and \textbf{off-face} settings partition the pixel-edit track by manipulation location, while \textbf{narrative audio} comprises word splices and recomposed footage with cloned narration. The first two settings test whether spatial localisation extends beyond conventional face-centric evidence, while the third tests sparse or narrative-level audio manipulations without requiring visual synthesis. A central feature of \bench{} is its use of \emph{matched controls}. Each fabricated sample is paired with controls that preserve the unmanipulated modality and relevant processing chain while removing the manipulation of interest. This reduces confounding from synthesis, splicing, recomposition, and signal-processing artefacts, allowing performance to more directly reflect the intended forensic evidence. \bench{} contains 900 fabricated clips: 300 pixel edits spanning the face-region and off-face settings, 300 recompositions, and 300 word splices, with the latter two forming the narrative-audio setting, together with their matched controls. Temporal annotations are provided on a 20\,ms grid, and the visual subsets additionally include pixel-level manipulation masks. Full construction procedures, control design, quality control, annotations, and split details are provided in Sec. \ref{sec:supp-benchmark} of the supplementary material.
\section{Experiments}
\label{sec:experiments}

\subsection{Datasets and Evaluation Setup}
\label{subsec:setup}
We evaluate temporal forgery localisation on LAV-DF~\cite{cai2023glitch}, DDL~\cite{miao2025ddl}, and AV-Deepfake1M~\cite{cai2024av}, and evaluate fine-grained localisation on \bench{} (Sec.~\ref{sec:dataset}). The first three datasets contain audio-visual manipulations with temporal annotations and are also used for video-level detection. For LAV-DF, we report results on the test split. The test labels of AV-Deepfake1M are withheld, with evaluation available only through the challenge server. Following prior work~\cite{koutlis2026auvire, boldisor2026investigating,anshul2025intra}, we therefore report localisation results on the official validation set. From the original training set, we use $74{,}614$ videos for training and $7{,}387$ for internal validation, while the official $57{,}340$-video validation set is used only for the final evaluation. For DDL, we follow the protocol of the dataset authors. DDL groups its manipulations into several families, including swap, reenactment, and talking-head generation, which we additionally use for the open-set experiments in Sec.~\ref{subsec:attr-eval}.

\paragraph{Baselines and protocol.}
We compare with UMMAFormer~\cite{zhang2023ummaformer}, BA-TFD~\cite{cai2022you}, BA-TFD+~\cite{cai2023glitch}, DiMoDif~\cite{koutlis2024dimodif}, and AuViRe~\cite{koutlis2026auvire}. We retrain all baselines using the same data splits and re-evaluate them using the same metric implementation as our method.

\paragraph{Metrics.}
For temporal localisation, we report Average Precision (AP) and Average Recall (AR) at standard temporal IoU thresholds, following prior work~\cite{koutlis2026auvire}. We report AP at $\{0.5,0.75,0.9,0.95\}$ and AR at the proposal budgets shown in each table. Video-level detection is evaluated using AUC and AP. We report attribution accuracy for attribution, and Open Set Classification Rate (OSCR)~\cite{dhamija2018reducing}, Normalized Mutual Information (NMI), and Adjusted Rand Index (ARI) for open-set discovery.

\subsection{Comparison with the State of the Art}
\label{subsec:sota}
Tables~\ref{tab:lavdf}--\ref{tab:ddl} compare temporal localisation on LAV-DF, AV-Deepfake1M, and DDL. Our method performs best across all reported AP thresholds on the three datasets. The difference is most pronounced at the stricter IoU thresholds. At AP@0.95, our method obtains 69.21 on LAV-DF, 38.95 on AV-Deepfake1M, and 28.68 on DDL, compared with 45.84, 12.13, and 9.82, respectively, for the strongest baseline. This difference at high temporal IoU indicates more accurate localisation of manipulation boundaries. This performance is obtained within the memory-guided forensic pipeline supporting the other tasks in Sec.~\ref{sec:method}. 

\paragraph{Detection.} Video-level detection performance is close to saturation on these benchmarks, with the strongest methods exceeding $99.8$ AUC. Our method performs at the same level. We therefore focus the remaining experiments on localisation, attribution, and open-set discovery, where larger differences between methods remain.

\begin{table}[htbp]\centering\small
\caption{Temporal forgery localization on LAV-DF. Bold: best; underline: second.}
\label{tab:lavdf}
\resizebox{\linewidth}{!}{
\begin{tabular}{@{}l ccc cccc@{}}
\toprule
& \multicolumn{3}{c}{\textbf{AP}} & \multicolumn{4}{c}{\textbf{AR}} \\
\cmidrule(lr){2-4}\cmidrule(lr){5-8}
Method & @0.5 & @0.75 & @0.95 & @100 & @50 & @20 & @10 \\
\midrule
BA-TFD~\cite{cai2022you}              & 77.12 & 38.34 & 0.31 & 66.82 & 64.11 & 61.25 & 58.43 \\
BA-TFD+~\cite{cai2023glitch}          & 96.50 & 85.42 & 4.50 & 82.01 & 81.82 & 79.35 & 79.21 \\
UMMAFormer~\cite{zhang2023ummaformer} & 98.52 & 95.83 & 38.25 & 94.36 & 93.12 & 92.82 & 91.11 \\
DiMoDif~\cite{koutlis2024dimodif}     & 95.62 & 88.14 & 19.82 & 93.80 & 92.90 & 92.42 & 91.13 \\
AuViRe~\cite{koutlis2026auvire}       & \underline{98.52} & \underline{96.14} & \underline{45.84} & \underline{95.01} & \underline{94.85} & \underline{93.82} & \underline{93.42} \\
\midrule
Proposed (ours)                       & \textbf{99.44} & \textbf{98.73} & \textbf{69.21} & \textbf{97.54} & \textbf{96.30} & \textbf{96.12} & \textbf{95.71} \\
\bottomrule
\end{tabular}}
\end{table}

\begin{table}[t]\centering\small
\caption{Temporal forgery localization on AV-Deepfake1M.}
\label{tab:avdm}
\resizebox{\linewidth}{!}{
\begin{tabular}{@{}l cccc ccccc@{}}
\toprule
& \multicolumn{4}{c}{\textbf{AP}} & \multicolumn{5}{c}{\textbf{AR}} \\
\cmidrule(lr){2-5}\cmidrule(lr){6-10}
Method & @0.5 & @0.75 & @0.9 & @0.95 & @50 & @30 & @20 & @10 & @5 \\
\midrule
BA-TFD~\cite{cai2022you}              & 37.26 & 6.32 & 0.18 & 0.02 & 44.82 & 39.79 & 35.90 & 31.04 & 27.15 \\
BA-TFD+~\cite{cai2023glitch}          & 43.84 & 14.32 & 0.51 & 0.02 & 47.15 & 44.50 & 41.28 & 34.08 & 29.73 \\
UMMAFormer~\cite{zhang2023ummaformer} & 52.25 & 28.34 & 8.05 & 1.74 & 45.13 & 44.28 & 43.61 & 42.27 & 40.53 \\
DiMoDif~\cite{koutlis2024dimodif}     & 86.90 & 75.87 & 28.74 & 5.48 & 81.50 & 80.69 & 80.29 & 79.11 & 76.65 \\
AuViRe~\cite{koutlis2026auvire}       & \underline{96.24} & \underline{90.51} & \underline{42.85} & \underline{12.13} & \underline{86.02} & \underline{85.75} & \underline{85.54} & \underline{85.12} & \underline{83.84} \\
\midrule
Proposed (ours)                       & \textbf{98.62} & \textbf{96.32} & \textbf{65.74} & \textbf{38.95} & \textbf{94.35} & \textbf{93.73} & \textbf{93.51} & \textbf{92.82} & \textbf{91.82} \\
\bottomrule
\end{tabular}}
\end{table}

\begin{table}[htbp]
\centering
\small
\caption{Temporal forgery localization on DDL. 
\textbf{Bold}: best; \underline{underline}: second best.}
\label{tab:ddl}
\resizebox{\linewidth}{!}{
\begin{tabular}{@{}l cccc ccccc@{}}
\toprule
& \multicolumn{4}{c}{\textbf{AP}} & \multicolumn{5}{c}{\textbf{AR}} \\
\cmidrule(lr){2-5}\cmidrule(lr){6-10}
Method & @0.5 & @0.75 & @0.9 & @0.95 & @50 & @30 & @20 & @10 & @5 \\
\midrule
BA-TFD~\cite{cai2022you}            & 38.42 & 3.41 & 0.01 & 0.00 & 38.51 & 31.45 & 28.91 & 26.36 & 21.75 \\
BA-TFD+~\cite{cai2023glitch}        & 41.64 & 8.31 & 0.05 & 0.00 & 42.87 & 33.23 & 31.79 & 28.21 & 25.15 \\
UMMAFormer~\cite{zhang2023ummaformer} & 48.23 & 26.10 & 4.53 & 0.17 & 41.51 & 38.36 & 37.10 & 34.35 & 32.76 \\
DiMoDif~\cite{koutlis2024dimodif}   & 84.29 & 72.62 & 26.25 & 3.80 & 78.59 & 76.38 & 75.53 & 74.85 & 73.90 \\
AuViRe~\cite{koutlis2026auvire}     & \underline{93.35} & \underline{89.13} & \underline{40.50} & \underline{9.82} & \underline{85.78} & \underline{83.60} & \underline{81.95} & \underline{80.40} & \underline{68.53} \\
\midrule
\textbf{Ours}                       & \textbf{97.22} & \textbf{95.45} & \textbf{52.76} & \textbf{28.68} & \textbf{92.52} & \textbf{90.83} & \textbf{85.46} & \textbf{83.72} & \textbf{78.15} \\
\bottomrule
\end{tabular}}
\end{table}

\subsection{Ablation Study}
\label{subsec:ablation}
We ablate the main components of the proposed memory on DDL (Table~\ref{tab:ablation}). Rather than reporting all metrics for each configuration, we report the metrics most directly affected by the component being removed. 

The largest change in temporal localisation occurs when the memory is removed, which reduces AP@0.75 from 95.4 to 62.8. Replacing the star-graph read with mean pooling decreases the performance to 75.1, and also reduces OSCR from 0.82 to 0.54. The frozen encoders account for part of the gain, but a large feature-controlled margin remains: on the same frozen features, UMMAFormer and our memory-free temporal head reach 54.5 and 62.8 AP@0.75, respectively, versus 95.4 for the full model. These results indicate that both retaining the hierarchical memory and explicitly reading its local structure are important for localisation. 

The refinement policy also strongly affects downstream behaviour. With the memory structure fixed, replacing forensic-consistency-gated refinements with ungated EMA reduces attribution from 90.8\% to 76.2\% and OSCR from 0.82 to 0.68. Using compatibility-only gating alone also produces inferior results: 77.83\% attribution accuracy and 0.71 OSCR. The modality-specific trees also matter: replacing them with a single shared tree reduces attribution accuracy to 81.5\%. 

We next test the separation between localisation and attribution representations. Attribution retains fixed generator centroids but queries them using memory-conditioned encoder evidence; memory ablations can therefore affect the attribution query while the underlying generator references remain unchanged. Forcing attribution through the localisation representation directly tests our central design hypothesis and reduces accuracy from 90.8\% to 83.7\%, supporting complementary rather than fully shared forensic representations. Removing cross-modal coupling reduces multimodal AP@0.75 from 95.4 to 83.9, while removing replay reduces attribution accuracy after prolonged refinement from 90.8\% to 80.7\%. Overall, relational memory reading supports temporal localisation, while memory-conditioned evidence also contributes to attribution against fixed generator references.

\begin{table}[t]
\centering
\small
\setlength{\tabcolsep}{4pt}
\caption{Component ablation on DDL. Each block removes one mechanism from the full model (top row). We report temporal AP@0.75/0.95 (Temp. AP), attribution accuracy (Attr.), and OSCR (held-out family: swap). Dashes denote unevaluated metrics.}
\label{tab:ablation}
\resizebox{\linewidth}{!}{
\begin{tabular}{@{}l cc c c@{}}
\toprule
\textbf{Configuration} & \multicolumn{2}{c}{\textbf{Temp.\ AP}} & \textbf{Attr.} & \textbf{OS} \\
\cmidrule(lr){2-3}
 & @.75 & @.95 & acc & OSCR \\
\midrule
\textbf{Full model} & 95.45 & 28.68 & 90.83 & 0.82 \\
\midrule
\multicolumn{5}{@{}l}{\emph{Memory (Sec.~\ref{subsec:memory})}}\\
\quad UMMAFormer$^{\S}$ & 54.52 & 11.33 & -- & -- \\
\quad \textsc{No Memory$^{\S}$}      & 62.82 & 18.63 & --  & --  \\
\quad mean-pool read (no star-graph)          & 75.14 & 23.32 & 74.88  & 0.54 \\
\midrule
\multicolumn{5}{@{}l}{\emph{Forensic-gated refinement (Sec.~\ref{subsec:memory})}}\\
\quad ungated EMA          & 79.42  & 24.82  & 76.25 & 0.68 \\
\quad compatibility-only gate & 80.03 & 25.45  & 77.83 & 0.71\\
\quad w/o cross-modal consistency       & 81.85  & 26.32  & 79.31  & 0.78 \\
\midrule
\multicolumn{5}{@{}l}{\emph{Representation \& modality}}\\
\quad shared tree (not per-modality)          & --  & --  & 81.50 & --  \\
\quad shared repr.\ (attr.\ from loc.\ protos)& --  & --  & 83.66 & --  \\
\midrule
\multicolumn{5}{@{}l}{\emph{Auxiliary}}\\
\quad no cross-modal coupling                 & 83.91 & 26.74 & --  & --  \\
\quad no replay                               & --  & --  & 80.72$^{\dagger}$ & --  \\
\bottomrule
\end{tabular}}
\vspace{2pt}
\footnotesize
$^{\S}$on our frozen features; ``no memory'' uses our temporal head with the memory readout replaced by a linear projection.
$^{\dagger}$attribution accuracy after prolonged growth.
\end{table}

\subsection{Results on the Fine-Grained Benchmark}
\label{subsec:finegrained}




Table~\ref{tab:finegrained} shows our method leading all FOCAL settings, with the margin over AuViRe increasing from 7.5 AP@0.75 for face-region edits to 12.2 off-face and 14.6 for narrative audio. On matched identity/real-splice controls, false positives are 11.2\%/5.4\%, versus 41.5\%/18.5\% for AuViRe, indicating reduced reliance on synthesis and splicing artefacts. For pixel-level localisation, our method reaches 0.83 IoU on face-region and 0.78 on off-face edits; comparisons with TruFor and DeCLIP are in Sec.~\ref{sec:supp-benchmark} of the supplementary material.



\begin{table}[t]
\centering
\small
\setlength{\tabcolsep}{5pt}
\caption{FOCAL results. Top: AP@0.75 ($\uparrow$) by manipulation setting. Bottom: false-positive rate ($\downarrow$, \%) on matched controls, measured as clips with any predicted manipulation. Identity-splice retains synthesis without semantic change; real-splice retains splicing without synthesis. Best in \textbf{bold}.}
\label{tab:finegrained}
\begin{tabular}{@{}l ccc@{}}
\toprule
 & DiMoDif~\cite{koutlis2024dimodif}
 & AuViRe~\cite{koutlis2026auvire}
 & \textbf{Ours} \\
\midrule
\multicolumn{4}{@{}l}{\emph{AP@0.75} $\uparrow$} \\
\quad Face-region   & 71.3 & 84.8 & \textbf{92.3} \\
\quad Off-face      & 68.1 & 75.3 & \textbf{87.5} \\
\quad Narr.\ audio  & 62.6 & 70.2 & \textbf{84.8} \\
\midrule
\multicolumn{4}{@{}l}{\emph{Control FPR (\%)} $\downarrow$} \\
\quad Identity-splice & 49.3 & 41.5 & \textbf{11.2} \\
\quad Real-splice     & 24.8 & 18.5 & \textbf{5.4} \\
\bottomrule
\end{tabular}
\end{table}

\subsection{Attribution and Open-Set Analysis} \label{subsec:attr-eval} Using memory-conditioned frozen features queried against fixed generator centroids, our non-parametric attribution rule reaches 90.8\% accuracy without an attribution loss, versus 79.6\% for a trained classifier and 85.8\% for a Siamese verifier~\cite{abady2024siamese}. On DDL, unseen generators are routed to their correct known family in 96.5--97.8\% of cases. With the talking-head family held out from training and the initial memory, we obtain 0.75 OSCR (Siamese: 0.53), 0.79 NMI, and 0.64 ARI with held-out generators. Details are in Sec.~\ref{subsec:attr-eval_supp} of the supplementary material.

\section{Conclusion}
\label{sec:connclusion}

We presented a hierarchical memory framework that unifies temporal and spatial localisation, generator attribution, and open-set discovery for audio-visual forgeries. Across LAV-DF, AV-Deepfake1M, and DDL, the method improves temporal localisation, particularly at strict IoU thresholds, while FOCAL shows increasing gains as manipulated evidence moves beyond conventional face and voice priors. The experiments expose a key tension in forensic representation learning: localisation benefits from forensic-aware evidence evolution, discovery requires an adaptable taxonomy, whereas attribution requires stable generator-specific evidence. Our complementary representations address this tension through forensic-consistency-gated evidence refinement and stable source-specific evidence, while open-world discovery allows unseen manipulation evidence to associate with known families or form new forensic structure without test-time labels.


{
    \footnotesize
    \bibliographystyle{ieeenat_fullname}
    \bibliography{main}
}

\clearpage
\setcounter{page}{1}
\maketitlesupplementary

\section{\bench{} Benchmark: Construction Details} \label{sec:supp-benchmark} This section provides the construction and validation details for \bench{} introduced in the main paper. The benchmark is designed to separate fine-grained localisation from reliance on conventional face- or voice-centric forensic cues by varying where manipulated evidence occurs, its spatial and temporal extent, and the modality in which it appears. The three evaluation settings are (i) face-region and (ii) off-face visual localisation, both drawn from the pixel-edit track, and (iii) narrative audio, comprising partial-splice word edits and real-footage recomposition. We describe these construction pipelines, their matched controls, annotation procedures, quality control, and dataset composition below.

\subsection{Design principles} \label{sec:supp-design} The construction of \bench{} is guided by three principles. First, the benchmark varies the availability and locality of manipulation artefacts. Pixel edits introduce spatially localised visual evidence; word splices provide sparse, often sub-second synthetic-audio evidence; and recompositions contain no visual synthesis, requiring localisation from the manipulated narration and its audio--visual context. Second, each fabricated clip manipulates only one modality while the other remains authentic, allowing visual and audio evidence to be evaluated separately. Third, fabricated clips are paired with one or more \emph{matched controls} (Sec.~\ref{sec:supp-controls}) that preserve the unmanipulated modality and relevant processing chain while removing the manipulation under evaluation. This design helps distinguish responses to the intended manipulation from responses to incidental synthesis, splicing, recomposition, or signal-processing artefacts. Temporal ground truth is defined on a $20$\,ms grid, and the visual subset additionally provides pixel-level masks.

\subsection{Visual subset: pixel-level edits}
\label{sec:supp-visual}
The visual subset applies instruction-guided, spatially- and temporally-localised
edits to authentic talking-head footage using two video editors: Lucy-Edit~1.1 \footnote{https://huggingface.co/decart-ai/Lucy-Edit-1.1-Dev} and VideoCoF \footnote{https://github.com/knightyxp/VideoCoF}. The visual branch is built on VFHQ~\cite{xie2022vfhq}, released for non-commercial research use under terms following VoxCeleb \cite{chung2018voxceleb2}. Each source clip is driven
by a specification of one or more edits, each carrying a text instruction, an
optional time window, and a region hint. An edit is applied only within its
window and composited back into the original timeline, with all out-of-window
frames left as untouched originals; multiple, possibly overlapping edits per clip
are supported. To keep edited frames in exact correspondence with the source,
and therefore with the untouched audio, each window is processed in
consecutive chunks at the editor's native frame count rather than being
time-resampled, so every output frame maps one-to-one onto its source frame and
no drift is introduced against the audio track.

Edits span on-face attributes (e.g.\ lip colour, an added necklace or earrings) and off-face contextual content (e.g.\ a replaced picture within a background frame or altered flowers in a vase). The latter places manipulated evidence outside the facial region conventionally used by face-centric forensic methods.
Spatial ground truth begins as a per-frame manipulation mask obtained by
thresholded frame-differencing between original and edited frames inside each
window (with dilation and feathering); because these automatic masks are noisy,
every mask was manually corrected in CVAT \footnote{https://app.cvat.ai/} to yield the released pixel-level
ground truth. Temporal ground truth is the merged union of edit windows, and the
audio is the original recording re-muxed unchanged, so the visual subset is a
pure single-modality (visual) manipulation.

Every generated clip was reviewed under a structured quality-control protocol: a
reviewer records a verdict (Pass / Revise / Reject), whether the intended edit
occurred, $1$--$5$ realism and temporal-stability scores, whether the edit stayed
within its intended spatial region and temporal window. Only clips passing review were retained.

\subsection{Audio-visual subset: real-footage recomposition}
\label{sec:supp-recomp}
This track contains no visual synthesis: every frame is authentic footage, and
the manipulation is the recombination of genuine shots into a fabricated
narrative carried by cloned narration. Provenance-tracked, openly-licensed source
video (principally Wikimedia Commons \footnote{https://commons.wikimedia.org/wiki} and public-domain agency footage, for example, NASA Image and
Video Library \footnote{https://images.nasa.gov/}) is
classified from its metadata and assembled into fabricated news narratives, each
expressed as an ordered sequence of narrative segments with candidate shots. Approved
narratives are segmented into shots by a learned shot-boundary detector, each
shot is captioned by a vision-language model (Qwen2-VL-7B-Instruct \footnote{https://huggingface.co/Qwen/Qwen2-VL-7B-Instruct}), and candidate shots are matched to
each segment by a language model (Qwen3-4B-Instruct-2507 \footnote{https://huggingface.co/Qwen/Qwen3-4B-Instruct-2507}) under a deliberately loose topical-coupling
standard: Because the manipulated evidence is carried by the narration, candidate videos need only remain topically coherent with the narrative rather than provide a literal depiction. Multiple diverse compositions
are sampled per narrative with bounded shot reuse.

Each composition is rendered with realistic transitions and intermittent cloned
narration (Qwen3-TTS \footnote{https://huggingface.co/Qwen/Qwen3-TTS-12Hz-1.7B-Base}). The audio treatment is decided per segment: narration is
overlaid onto attenuated (ducked) authentic ambience where the source is non-speech, replaces
existing speech with a music bed plus narration where overlaying would produce
two simultaneous voices, and is omitted on talking-head and existing-speech
segments, which retain their original audio and act as in-video hard negatives. A
matched \emph{real-composition} control shares the identical video track but
carries only the pooled source audio, making the synthetic narration the sole
systematic difference between fake and control. Generation-time parameters
governing narration coverage, narration length, onset jitter relative to visual
cuts, acoustic matching, ducking depth, and transition style are varied across
the track to span a range of manipulation subtlety; the frame-level
synthetic-audio mask remains exactly labelled throughout.

\subsection{Audio-visual subset: partial-splice word edit}
\label{sec:supp-wordsplice}
This track leaves the video untouched and replaces a single content word within
an otherwise genuine utterance with cloned speech whose meaning materially
differs from the original. This branch is built on real videos obtained from CelebV-HQ~\cite{zhu2022celebv}, distributed for non-commercial research under a CC BY-NC-SA 4.0 licence. Single-speaker clips are transcribed and force-aligned
to word level; a local LLM (Qwen3-4B-Instruct-2507) proposes meaning-changing single-word substitutions
per in-context target, which are filtered for grammaticality, semantic change,
and syllable/duration feasibility, then passed through a human review gate that
reads each edit in context and approves, rejects, or revises it. Each approved
edit is synthesised as a complete edited sentence (never the word in isolation,
which would lack coarticulation) using Qwen3-TTS, the same cloning model used
for the recomposition narration. We use several seeds per edit; the seed whose
target word best matches the real span in duration, and local prosodic rate is
selected, and the residual mismatch is closed by bounded time-scaling. The
synthetic word is spliced in under a fixed-total-duration policy so the video
bitstream stays aligned, with the synthetic segment bandwidth-matched to the
source encoder's measured low-pass cutoff, RMS- and peak-matched to the
surrounding real audio, noise-floor-matched to avoid an unnatural silence, and
joined by equal-power crossfades. The result is quality-controlled on localised
transcription accuracy within a window around the target and on speaker-embedding
similarity, with failures discarded. Ground truth is a $20$\,ms frame-level mask
marking the spliced region plus one crossfade width on each side.

\subsection{Matched controls, annotations, and splits} \label{sec:supp-controls} Each fabricated sample is paired with controls that preserve the unmanipulated modality and relevant processing history while removing or altering the manipulation under evaluation. This allows responses to the intended forensic evidence to be distinguished from responses to codec, recomposition, synthesis, or splicing artefacts. The control design is as follows.

\begin{itemize}
  \item \textbf{Bona-fide.} The unmodified source passed through the identical
  codec chain as every fabricated arm. Any detector response here reflects
  encoding alone. The visual subset provides a re-encoded bona-fide control; the
  word-splice track provides one as well.

  \item \textbf{Real-composition} (recomposition track). The identical
  cross-source video track with audio consisting solely of the pooled source
  audio of its constituent shots, and no synthetic narration. It carries the same
  visual recomposition and transitions as the fake, so a detector firing on it is
  responding to recomposition cut-artefacts rather than to the synthetic
  narration that defines the manipulation.

  \item \textbf{Identity-splice} (word-splice track). The \emph{original} word is
  re-synthesised in the same cloned voice and spliced back at the same boundary
  with an identical processing history. The synthesis machinery is fully active, but there is \emph{zero semantic change}. A detector that fires only on the
  identity-splice control is therefore keying on synthesis artefacts, not on the
  meaning-changing manipulation.

  \item \textbf{Real-splice} (word-splice track). The \emph{real} target segment
  is cut from the source and crossfaded back over its own position. No synthesis
  is involved, but the signal-processing history, including crossfade, time-scaling invariance, and
  re-encode, is identical to the fake. A detector that fires on the real-splice
  control is responding to the splicing/signal processing artefacts rather than to synthetic
  content.
\end{itemize}

\noindent Together, identity-splice and real-splice decompose the word-splice
signal into its three plausible sources: (i) synthesis artefact, (ii) signal processing artefact, and
(iii) manipulated content, so that the fake-versus-bona-fide gap is no longer
confounded between them. All temporal labels use a $20$\,ms frame grid; the visual
subset additionally carries CVAT-corrected pixel masks. Train/test splits are source-video and speaker-disjoint, with splitting performed by source-clip identifier so that segments from the same recording never appear across splits.

\subsection{Scale and composition}
\label{sec:supp-scale}
\bench{} comprises $900$ fabricated clips, $300$ samples each for pixel edits,
recomposition, and word splices, together with their matched control and
bona fide clips. Clip durations range from roughly $4$\,s to several minutes
(median $10$\,s), with the recomposition track accounting for the longest items;
the combination of sparse, often sub-second manipulations inside clips that can
run for minutes is a deliberate source of temporal-localisation difficulty
relative to the short, uniform clips of prior benchmarks.
Table~\ref{tab:supp-benchmark} summarises the composition.

\begin{table*}[t]
\centering
\small
\setlength{\tabcolsep}{4pt}
\begin{tabular}{@{}llccll@{}}
\toprule
Type & Table~\ref{tab:finegrained} subset & \#Fakes & Synthesis model & Matched controls & Masks \\
\midrule
Pixel edit    & Face-region, Off-face & 300 & Lucy-Edit~1.1, VideoCoF & re-encoded bona-fide & 20\,ms + pixel (CVAT) \\
Recomposition & Narr.\ audio          & 300 & Qwen3-TTS (narration)   & real-composition     & 20\,ms \\
Word splice   & Narr.\ audio          & 300 & Qwen3-TTS               & bona-fide, identity-splice, real-splice & 20\,ms \\
\midrule
\textbf{Total} & & \textbf{900} & & & \\
\bottomrule
\end{tabular}
\caption{Composition of \bench{}. All clips manipulate exactly one modality,
leaving the other authentic. Durations range from $\sim$4\,s to several minutes
(median $10$\,s), with recomposition the longest. Splits are source-video- and
speaker-disjoint.}
\label{tab:supp-benchmark}
\end{table*}

\subsection{Qualitative Examples and Manipulation Granularity} \label{sec:supp-focal-qualitative}

\begin{figure*}[htbp] \centering \begin{subfigure}[t]{\textwidth} \centering \includegraphics[width=\linewidth]{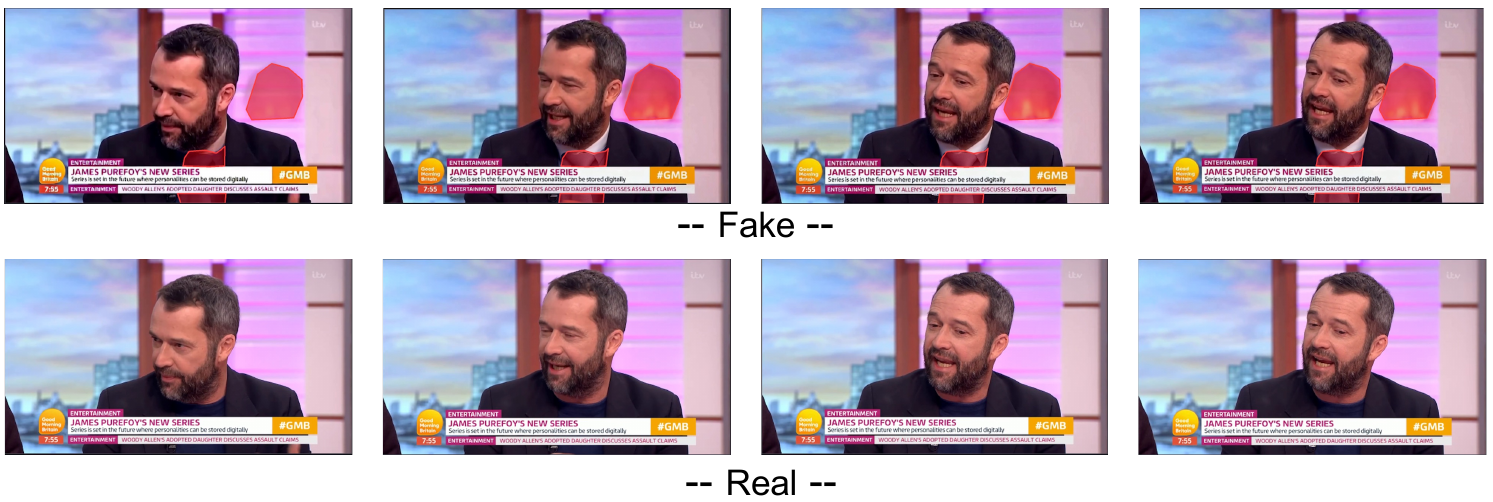} \caption{Multi-location manipulations} \end{subfigure} \begin{subfigure}[t]{\textwidth} \centering \includegraphics[width=\linewidth]{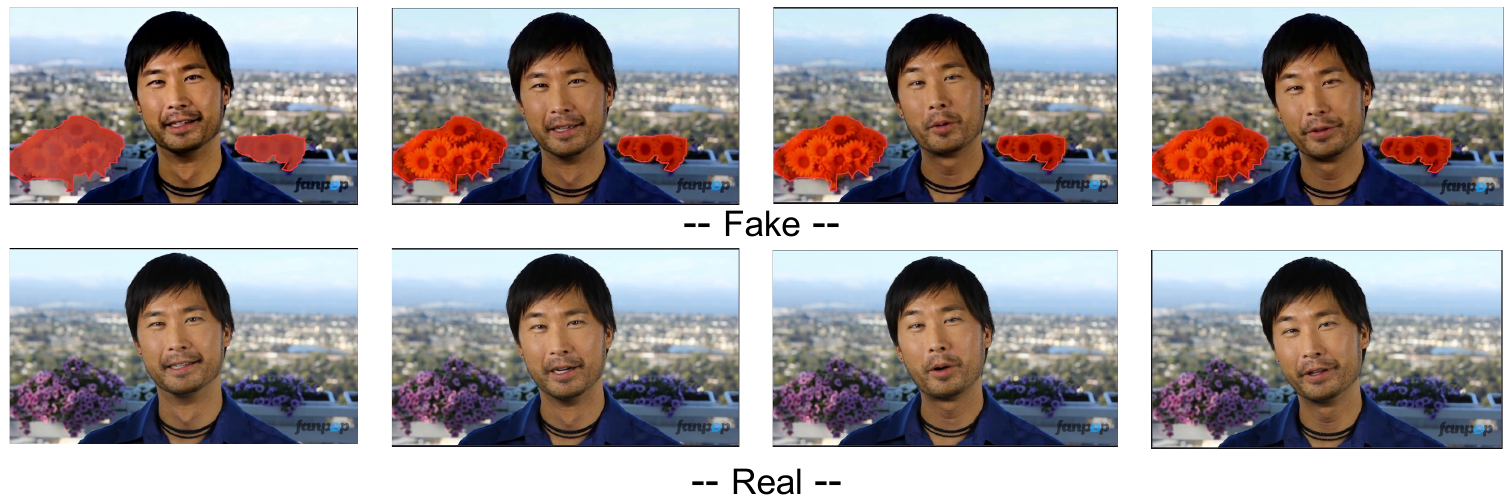} \caption{Static localised manipulation} \end{subfigure} \begin{subfigure}[t]{\textwidth} \centering \includegraphics[width=\linewidth]{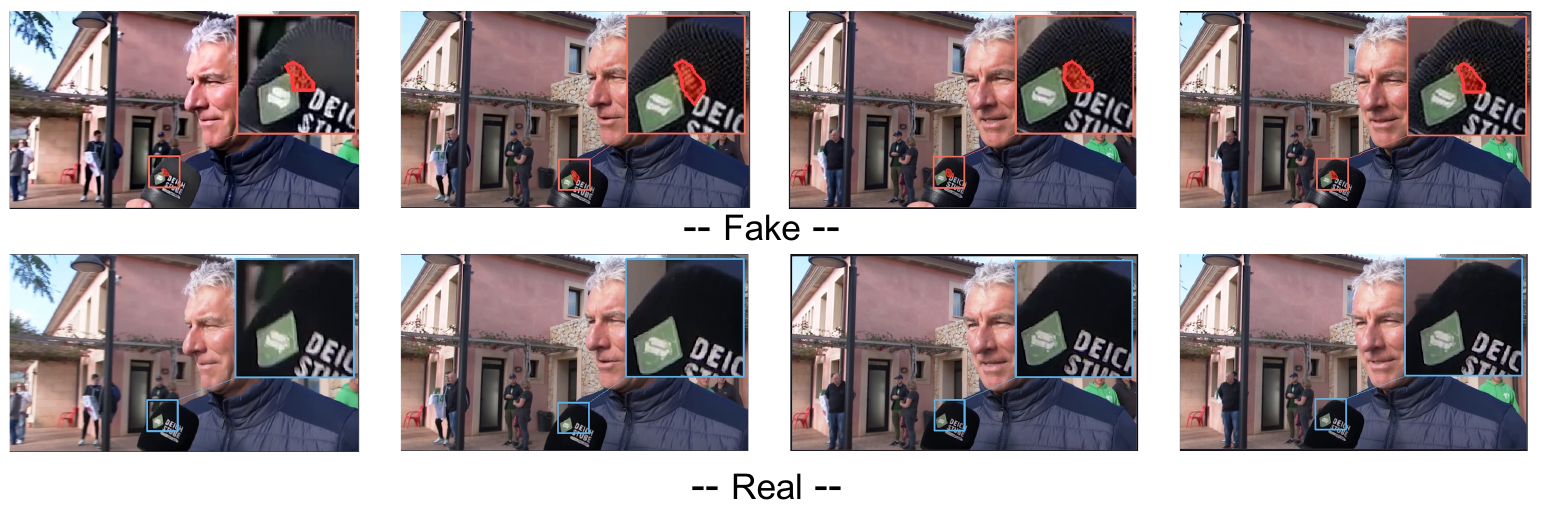} \caption{Fine-grained dynamic manipulation ($\sim$0.053\% of frame pixels)} \end{subfigure} \caption{\textbf{Representative visual manipulations in \bench{}.} Examples span (a) edits distributed across multiple spatial locations, (b) spatially localised static edits, and (c) fine-grained dynamic edits occupying only a small fraction of the frame. Manipulated sequences are shown above their corresponding real sequences; highlighted regions indicate the manipulated support.} \label{fig:qual-focal} \end{figure*}

Figure~\ref{fig:qual-focal} illustrates the spatial and temporal variation within the visual subset of \bench{}. The examples range from edits distributed across multiple spatial locations (Fig.~\ref{fig:qual-focal}a), to spatially localised edits that remain approximately fixed over time (Fig.~\ref{fig:qual-focal}b), and fine-grained manipulations whose support varies across the sequence (Fig.~\ref{fig:qual-focal}c). In the final example, the manipulated region occupies only approximately $0.053\%$ of the frame pixels. Together, these cases complement the face-region/off-face distinction used in the main evaluation by showing variation in manipulation location, spatial extent, and temporal behaviour within the visual subset itself. The paired real sequences provide the corresponding unmodified content, while the pixel-level masks define the manipulated support used for spatial evaluation. The visual subset therefore evaluates localisation across manipulations ranging from persistent contextual changes to small dynamic edits, rather than assuming a fixed spatial support or manipulation scale. The recomposition and partial-splice word-edit subsets contain no visual manipulation and are therefore not meaningfully represented by static real/fake frame comparisons. Representative examples are provided as accompanying supplementary videos, where the manipulated audio intervals and their temporal audio--visual context can be inspected directly.

\subsection{Data provenance and licensing} FOCAL builds on public datasets, including VFHQ~\cite{xie2022vfhq} and CelebV-HQ~\cite{zhu2022celebv}, with all derived data released subject to the licensing and attribution requirements of the respective sources. Where redistribution of source-derived media is restricted, we release the corresponding annotations, manipulation specifications, and generation pipeline to support local reconstruction from legitimately obtained source data. FOCAL is intended solely for research in multimedia forensics and media integrity, with access provided through a gated process.

\subsection{Pixel-level spatial localisation on FOCAL}
\label{sec:focal_supp}
We evaluate spatial localisation on the visual subset of FOCAL, using the CVAT-corrected pixel masks as ground truth. Metrics are computed per frame over all frames within the manipulated windows and averaged
over clips. Predicted maps are binarised for this evaluation. We compare with TruFor~\cite{guillaro2023trufor} and
DeCLIP~\cite{smeu2025declip}.

\begin{table}[htbp]
\centering
\small
\setlength{\tabcolsep}{4pt}
\begin{tabular}{@{}l cc cc}
\toprule
 & \multicolumn{2}{c}{Face-region}
 & \multicolumn{2}{c}{Off-face} \\
\cmidrule(lr){2-3}\cmidrule(lr){4-5}
Method & IoU$\uparrow$ & F1$\uparrow$ & IoU$\uparrow$ & F1$\uparrow$ \\
\midrule
TruFor~\cite{guillaro2023trufor} & 0.78 & 0.85 & 0.63 & 0.75 \\
DeCLIP~\cite{smeu2025declip}     & 0.79 & 0.87 & 0.64 & 0.80  \\
\textbf{Ours}                    & \textbf{0.83} & \textbf{0.93} & \textbf{0.78} & \textbf{0.89} \\
\bottomrule
\end{tabular}
\caption{Pixel-level spatial localisation on the FOCAL visual subset. IoU and F1 are computed on manipulated frames. Best in \textbf{bold}.}
\label{tab:focal_spatial}
\end{table}

Table~\ref{tab:focal_spatial} reports the results. Our spatial reader follows the DeCLIP decoder design~\cite{smeu2025declip}, but additionally conditions the frozen CLIP patch representation on the corresponding memory readout before decoding. Our method achieves 0.83 IoU on face-region and 0.78 on off-face edits, exceeding both DeCLIP and TruFor. The larger advantage on off-face edits is consistent with memory-conditioned decoding helping localise small forensic evidence beyond conventional facial regions; the smallest edits (e.g.\ Fig.~2c, about 0.053\% of frame pixels) remain challenging.

\section{Memory Refinement and Update Procedures}

\subsection{Star-Graph Refinement} \label{sec:supp_star_graph}

This section provides the full graph-refinement formulation omitted from Sec.III.B of the main paper. Within each modality, a manipulation family $c$ is represented by a parent prototype $p_c$ and a fixed bank of child prototypes $\{q_{c,k}\}_{k=1}^{K}$. We organise these prototypes as a shallow star graph centred on $p_c$, such that refinement exchanges information between a family representation and its constituent evidence before memory retrieval.

Before a query is compared against the tree, each parent is refined jointly with its children so that the parent representation reflects the sub-types observed beneath it. For a parent $c$ we form a star graph on nodes $\mathcal{N}_c=\{p_c\}\cup\{q_{c,k}\}_{k=1}^{K}$, with edges connecting the parent to each child alongside self-loops (adjacency $\mathbf{A}$). Let $h_i^{(0)}=\pi(n_i)$ for $n_i\in\mathcal{N}_c$, with initial edge features defined from both endpoints as, \begin{equation} e_{ij}^{(0)} = W_{e}\,[\,h_i^{(0)};\,h_j^{(0)};\,h_i^{(0)}-h_j^{(0)};\,h_i^{(0)}\odot h_j^{(0)}\,]. \end{equation} Each layer $\ell$ performs a residual, gated message-passing update. Edges are updated using both endpoints together with their previous state, \begin{equation} e_{ij}^{(\ell)} = e_{ij}^{(\ell-1)} + \phi\!\big(\mathrm{LN}(A h_i^{(\ell-1)} + B h_j^{(\ell-1)} + E\,e_{ij}^{(\ell-1)})\big), \end{equation} and are converted into per-channel gates normalised over the valid neighbours of $i$, \begin{equation} \label{eq:gate} \eta_{ij}^{(\ell)} = \operatorname*{softmax}_{j\,\in\,\mathcal{N}(i)}\big(\sigma(e_{ij}^{(\ell)})\big)\;\in\;\mathbb{R}^{d}, \end{equation} where $\sigma$ denotes the logistic function and the softmax is applied independently per channel over neighbours admitted by $\mathbf{A}$. Nodes are then updated through gated aggregation with a residual connection, \begin{align} u_i^{(\ell)} &= \phi\!\big(\mathrm{LN}(U h_i^{(\ell-1)} + \textstyle\sum_{j\in\mathcal{N}(i)} \eta_{ij}^{(\ell)}\odot V h_j^{(\ell-1)})\big),\\ h_i^{(\ell)} &= (1-\beta)\,h_i^{(\ell-1)} + \beta\,u_i^{(\ell)}\,\mathbb{1}[\deg(i)>0], \label{eq:node-update} \end{align} with fixed residual weight $\beta$ and Gaussian Error Linear Unit (GELU) activation $\phi$. After $L$ layers, we obtain the refined parent $\tilde{p}_c=h_{p_c}^{(L)}$ and refined children $\tilde{q}_{c,k}=h_{q_{c,k}}^{(L)}$. This refinement allows a parent prototype to incorporate evidence from its children before similarity is evaluated. The edge updates condition each message on both endpoints, while the gates allow the model to suppress uninformative relationships. Equally important, the residual update in Eq.~\eqref{eq:node-update} preserves accumulated prototype structure during refinement, preventing later updates from overwhelming established forensic evidence. The overall design follows the residual gated graph convolution family of \cite{dwivedi2023benchmarking}, adapted here to operate on per-family prototype hierarchies.

\subsection{Training-Time Memory Read and Write} \label{sec:supp_train_memory} 

Algorithm~\ref{alg:memory} summarises the complete memory operation for a training query. Each query is first read from the graph-refined hierarchy. During training, label-routed observations subsequently refine the corresponding fixed evidence bank using the forensic-consistency gate of Sec.III.B of the main paper. The gate combines representation compatibility, localisation reliability, and cross-modal consistency to control the influence of each observation. All prototype updates are gradient-free and do not alter the number of evidence modes within a known family.

\begin{algorithm}[t] \caption{Read and forensic-consistency-gated refinement for one query} \label{alg:memory} \small \begin{algorithmic}[1] \Require query $z$; tree $\mathcal{T}$; label-routed parent $c$ \State refine $\{\tilde{p}_c,\tilde{q}_{c,k}\}$ by $L$ star-graph layers \State $\zeta \gets \pi(z)$;\quad $s^{\mathrm{p}}\gets \max_c \cos(\zeta,\tilde p_c)$;\quad $c^\star,k^\star \gets$ best parent, child \State $r \gets W_o\,\rho([\tilde p_{c^\star};\tilde q_{c^\star,k^\star}])$;\quad $a \gets (c^\star,s^{\mathrm{p}},c^\dagger)$ \If{training} \State $g^m(z)\gets$ forensic-consistency gate \Comment{Eq.~\eqref{eq:forensic-gate}} \State $q_{c,k^\star}\gets\operatorname{Norm}[(1-\alpha g^m(z))q_{c,k^\star}+\alpha g^m(z)z]$ \State update $p_c$ from the mean of its $K$ children \EndIf \State \Return $r,a$ \end{algorithmic} \end{algorithm}

\subsection{Test-Time Open-World Family Discovery} \label{sec:supp_open_set} Algorithm~\ref{alg:openset} gives the complete causal test-time update procedure corresponding to Sec.III.C of the main paper. Known parents learned during training remain frozen. For each clip predicted to contain manipulated evidence, the resulting query is compared with the nearest known and discovered parents. Confidently known evidence leaves the memory unchanged; evidence sufficiently similar to an existing discovered family is absorbed into that family; otherwise, a new discovered parent is created. The discovered taxonomy is capacity-bounded through consolidation or eviction, while known families are never modified.

\begin{algorithm}[t]
\caption{Unsupervised test-time observation of one clip}
\label{alg:openset}
\small
\begin{algorithmic}[1]
\Require clip features $x$; localiser fake-mask $\mathbf{f}$; frozen known parents; discovered parents
\State $z \gets \text{mean-pool}(x,\,\mathbf{f})$;\quad \textbf{skip} if no predicted-fake frame
\State $s_{\text{kn}}\gets \max_{c\in\text{known}}\cos(\zeta,\tilde p_c)$;\quad $s_{\text{dc}}\gets \max_{c\in\text{disc}}\cos(\zeta,\tilde p_c)$
\If{$s_{\text{kn}} \ge \theta_{\text{kn}}$}
    \State \textbf{assign} to known parent \Comment{memory unchanged}
\ElsIf{$s_{\text{dc}} \ge \theta_{\text{dc}}$}
    \State update nearest discovered parent by moving average \Comment{gradient-free}
\Else
    \State \textbf{create} new discovered parent $\gets z$
    \While{$|\text{disc}| > P_{\max}$}
        \State merge nearest pair if $\cos \ge \theta_{\text{mrg}}$, else evict stalest \Comment{never the real family}
    \EndWhile
\EndIf
\State \Return decision
\end{algorithmic}
\end{algorithm}

\section{Training} \label{sec:sup-training}
\paragraph{Pipeline.} Training proceeds in three stages that reflect the separation between representation learning, memory initialisation, and localisation training. First, the frozen encoders are run once over the training set and their per-frame features are cached, so that all subsequent stages operate on fixed representations. Second, the memory is initialised. A fixed bank of $K$ localisation prototypes per known family is seeded by $k$-means over fake-pooled features grouped by manipulation type (Sec.~\ref{subsec:memory}), while the fixed generator-centroid buffers are clustered per generator whenever this information is available in the training data (Sec.~\ref{subsec:attribution}). The resulting localisation memory and attribution bank therefore share the same encoder features but serve different taxonomies and objectives. Third, the temporal and spatial localisation pathways are optimised separately. The attribution centroid buffers seeded in stage two remain fixed throughout training, while the shared projection used by the spatial and attribution readers is learned from spatial mask supervision. 

\paragraph{Objective.} The temporal pathway is supervised only for detection and temporal grounding. With per-frame logits for frame, start, and end prediction, each trained by masked binary cross-entropy against the temporal annotations, and a clip-level detection term derived from the maximum frame logit, the objective is: \begin{equation} \label{eq:loss} \mathcal{L} = \mathcal{L}_{\text{frame}} + \lambda_b \big( \mathcal{L}_{\text{start}} + \mathcal{L}_{\text{end}} \big) + \lambda_c \mathcal{L}_{\text{clip}} + \lambda_r \mathcal{L}_{\text{replay}}, \end{equation} where $\mathcal{L}_{\text{clip}}$ is the clip-level binary cross-entropy computed from the maximum frame logit, $\lambda_b$, $\lambda_c$, and $\lambda_r$ weight the boundary, clip-level, and replay losses, respectively, and $\mathcal{L}_{\text{replay}}$ is defined in Eq.~\eqref{eq:replay} below. Padded frames are excluded from all temporal loss terms. Notably, there is no invariance objective and no attribution loss. Equation~\eqref{eq:loss} optimises the temporal localisation pathway, while the spatial projection is learned separately from mask supervision as described below. Attribution then compares the resulting memory-conditioned evidence with fixed generator centroids mapped into the same latent space, without attribution loss. 

\paragraph{Spatial supervision.} The spatial reader is trained independently of the temporal localisation path. Frozen CLIP patch features are conditioned on the corresponding fixed memory readout and mapped through the shared projection before DeCLIP-style decoding. The resulting per-pixel manipulation logit map is supervised using the ground-truth manipulation masks, \begin{equation} \mathcal{L}_{\text{spatial}} = \mathcal{L}_{\text{BCE}} + \mathcal{L}_{\text{Dice}}, \end{equation} encouraging both accurate pixel classification and mask-level overlap. This optimisation updates the projection and spatial decoder while the visual encoder, memory readout, and generator-centroid buffers remain fixed. No attribution loss is used.

\paragraph{Replay regularisation.} The replay term guards the known-family evidence structure against drift as prototypes evolve under gradient-free refinement. At each optimisation step, up to $n_r$ child prototypes are sampled from the memory. Each sampled child is projected and graph-refined jointly with the current parents and then scored against all parents by cosine similarity. The replay loss is a temperature-scaled cross-entropy requiring every sampled child to remain attributable to the parent that owns it, \begin{equation} \label{eq:replay} \mathcal{L}_{\text{replay}} = \frac{1}{|\mathcal{B}_r|} \sum_{q_{c,k}\in\mathcal{B}_r} \mathrm{CE} \!\Big( \cos\big( \pi(q_{c,k}), \{\tilde p_{c'}\}_{c'} \big) /\tau, \;\; c \Big), \end{equation} where $\mathcal{B}_r$ denotes the sampled set of child prototypes and $c$ indexes the parent that owns $q_{c,k}$. This loss regularises the projection and graph-refinement parameters so that children remain associated with their intended family even as forensic-gated updates modify the underlying prototypes. The frozen attribution centroids of Sec.~\ref{subsec:attribution} are unaffected by this term. 

\paragraph{Memory refinement during training.} After each optimisation step, the memory observes the batch under its manipulation-type labels and applies the forensic-consistency-gated refinement of Sec.~\ref{subsec:memory}. The gate combines compatibility with the assigned evidence mode, the corresponding localisation loss, and cross-modal consistency when paired evidence is available. For unimodal observations, the cross-modal disagreement is set to zero so that this factor is neutral. Prototype updates are performed gradient-free; only Eq.~\eqref{eq:loss} drives backpropagation. For paired audio--visual observations, cross-modal disagreement is computed as $d_{\mathrm{cm}}=1-\cos(\bar r^v,\bar r^a)$, where $\bar r^v$ and $\bar r^a$ denote the temporally pooled modality-specific memory readouts over the manipulated interval. 

\paragraph{Update order.} Each training batch is processed in two phases. First, Eq.~\eqref{eq:loss} (including $\mathcal{L}_{\text{replay}}$) is backpropagated and the trainable parameters are updated. The memory then processes the same batch with gradients disabled and applies the forensic-consistency-gated refinement of Sec.~\ref{subsec:memory}, using localisation signals from the updated localiser. Prototype buffers therefore evolve only through these gradient-free updates, once per batch and after the optimisation step, and never through backpropagation. 

\paragraph{Continual-learning safeguards.} Beyond replay regularisation, training includes an explicit consolidation phase. After a warmup of $E_{\text{w}}$ epochs, the projection, graph-refinement, fusion, and readout modules are frozen (or optionally updated with a heavily reduced learning rate). Early epochs therefore adapt the representation to the task, while later epochs consolidate the learned evidence structure and reduce drift as the memory continues to refine its prototypes. 

\paragraph{Optimisation.} All trainable parameters are optimised using AdamW with gradient-norm clipping. The localisation network and memory backbone form separate parameter groups with independent learning rates, the latter scaled by a factor $s_{\text{bb}}$. Unless stated otherwise, we use a base learning rate of $2\times10^{-4}$, weight decay $10^{-4}$, batch size $8$, fused dimension $D=256$, and train for $20$ epochs, selecting the checkpoint with the best validation temporal $\mathrm{IoU}$-$F_1$. Loss weights are $\lambda_b=1.0$, $\lambda_c=0.5$, and $\lambda_r=0.1$. $n_r$ is set to 64. 


Each known family uses a fixed bank of $K$ evidence modes. Prototype refinement uses maximum update rate $\alpha$, compatibility threshold $\tau_r$, and temperatures $T_r$, $T_{\mathrm{loc}}$, and $T_{\mathrm{cm}}$ for the three factors of the forensic-consistency gate. We use $K=40$, $\alpha=0.30$, $\tau_r=0.40$, $T_r=0.3$, $T_{\mathrm{loc}}=0.35$, and $T_{\mathrm{cm}}=0.25$.

For open-world discovery, we use $\theta_{\mathrm{kn}}=\theta_{\mathrm{dc}}=0.35$, with at most $P_{\max}=32$ discovered parents; on overflow, parents with similarity above $\theta_{\mathrm{mrg}}=0.92$ are merged, otherwise the stalest is evicted. The shared readout dimension is $D=256$. Replay samples up to $n_r=64$ child prototypes with loss weight $\lambda_r=0.1$.


\section{Detailed Attribution and Open-Set Analysis}
\label{subsec:attr-eval_supp}

We evaluate the two capabilities introduced beyond localisation: generator attribution (Sec.~\ref{subsec:attribution}) and test-time open-world discovery (Sec.~\ref{subsec:openset}). 

\subsection{Per-generator attribution.}
\textbf{Protocol.} Attribution is evaluated on the DDL dataset over 7 visual and 3 audio generators. All methods use the same frozen encoder features and the same predicted-fake frames. Our attribution reader additionally conditions its query on the fixed memory readout before projection, while the compared attribution baselines operate on the corresponding pooled frozen features. At the individual-generator level, our model obtains 87.5\% attribution accuracy for visual manipulations and 94.1\% for audio manipulations, with an overall accuracy of 90.8\% (Table~\ref{tab:attr_baselines}).

\noindent\textbf{Baselines.} (i) \emph{Classifier}: MLP trained with cross-entropy on generator labels over the pooled features.
(ii) \emph{Siamese verifier}, following~\cite{abady2024siamese} we trained a Siamese model to attribute a query to the reference generator with the highest verification score. The evaluations are presented in Table \ref{tab:attr_baselines}. Overall, the proposed method achieves the strongest attribution performance without generator-label supervision or a dedicated parametric attribution classifier. Attribution is stronger for audio in these experiments, although the present results do not isolate whether this difference arises from the encoders, the data, or the manipulation generators. 

\begin{table}[h]
\centering
\small
\resizebox{\columnwidth}{!}{%
\begin{tabular}{lccc}
\toprule
Method & Visual & Audio & Overall \\
\midrule
Classifier & 73.8 & 85.4 & 79.6 \\
Siamese~\cite{abady2024siamese} & 82.1 & 89.5 & 85.8 \\
Memory-cond.\ + fixed centroids (ours)  & 87.5 & 94.1 & 90.8 \\
\bottomrule
\end{tabular}}
\caption{Generator attribution accuracy (\%). All methods use the same frozen encoder features and predicted-fake frames; ours additionally conditions the attribution query on the fixed memory readout.}
\label{tab:attr_baselines}
\end{table}

\subsection{Open-world discovery.} We evaluate open-world forensic discovery on DDL. Unlike AV-Deepfake1M, DDL provides several manipulation families with multiple generators, which allows us to evaluate the two levels represented by the memory: an unseen generator within a known family and an unseen manipulation family. We consider these settings separately. For an unseen generator belonging to a known family, the family remains represented in the memory and we measure whether the unseen generator is routed to the correct parent. For an unseen family, the entire family is removed from training and from the initial memory, and we evaluate whether the incoming samples are separated from the known families and form new memory entries. No labels are used to update the memory at test time. 

\paragraph{Novel generator.} We hold out one generator from each DDL family: Uniface from swap, DreamTalker from talking-head, and MimicMotion from reenactment. The remaining generators from each family are retained during training. We measure the fraction of held-out samples assigned to the correct family parent. As shown in Table~\ref{tab:openset}, the correct-parent rate is 97.8\% for Uniface, 96.5\% for DreamTalker, and 97.2\% for MimicMotion. Thus, in this setting, an unseen generator is usually associated with its existing manipulation family rather than treated as belonging to another family. 

\paragraph{Novel family.} We next evaluate family-level open-set discovery by removing each manipulation family in turn from training and memory initialisation. We report OSCR ~\cite{dhamija2018reducing} together with NMI and ARI between discovered clusters and ground-truth held-out generators. NMI and ARI include all held-out samples, retaining missed detections and assignments to existing families as errors; the number of discovered versus true clusters indicates under- or over-clustering. Across swap, reenactment, and talking-head holdouts, the method achieves OSCRs of 0.82, 0.76, and 0.75, with NMI of 0.88, 0.83, and 0.79, respectively (Table~\ref{tab:openset}). For reenactment and talking-head, the discovered structure matches the two held-out generators, while swap yields two clusters for three generators. Together with the generator-holdout experiment, these results distinguish routing within the known taxonomy from open-world discovery: unseen generators can remain associated with existing families, while evidence from an absent family forms new forensic structure.

\begin{table}[t]
\centering
\small
\setlength{\tabcolsep}{5pt}
\caption{Unsupervised open-world discovery on DDL, evaluated under generator- and family-level holdouts. \textbf{Top:} novel
generator held out with its family present---routing measured by correct-parent
rate. \textbf{Bottom:} a whole family (e.g. talking-head) held out---discovery
measured by OSCR and by NMI/ARI against the true generator over all held-out clips,
with discovered-cluster count. No labels are used at test time.}
\label{tab:openset}
\resizebox{\linewidth}{!}{
\begin{tabular}{@{}l cccc@{}}
\toprule
\multicolumn{5}{@{}l}{\emph{Novel generator, family present (known-family routing)}}\\
\midrule
Held-out generator & \multicolumn{2}{c}{True family} & \multicolumn{2}{c}{Correct-parent rate} \\
\midrule
Uniface      & \multicolumn{2}{c}{swap}        & \multicolumn{2}{c}{97.8} \\
DreamTalker  & \multicolumn{2}{c}{talking-head}& \multicolumn{2}{c}{96.5} \\
MimicMotion & \multicolumn{2}{c}{reenact} & \multicolumn{2}{c}{97.2} \\
\midrule
\multicolumn{5}{@{}l}{\emph{Novel family, held out entirely (family discovery)}}\\
\midrule
Held-out family & OSCR & NMI & ARI & \#clust.\,/\,true \\
\midrule
swap & 0.82 & 0.88 & 0.71 & 2\,/\, 3 \\
reenact & 0.76 & 0.83 & 0.67 & 2\,/\, 2 \\
talking-head & 0.75 & 0.79 & 0.64 & 2\,/\, 2 \\
\bottomrule
\end{tabular}}
\end{table}

\subsection{Visualising Open-Set Organisation}

\begin{figure*}[t] \centering \begin{subfigure}[t]{0.49\textwidth} \centering \includegraphics[width=\linewidth]{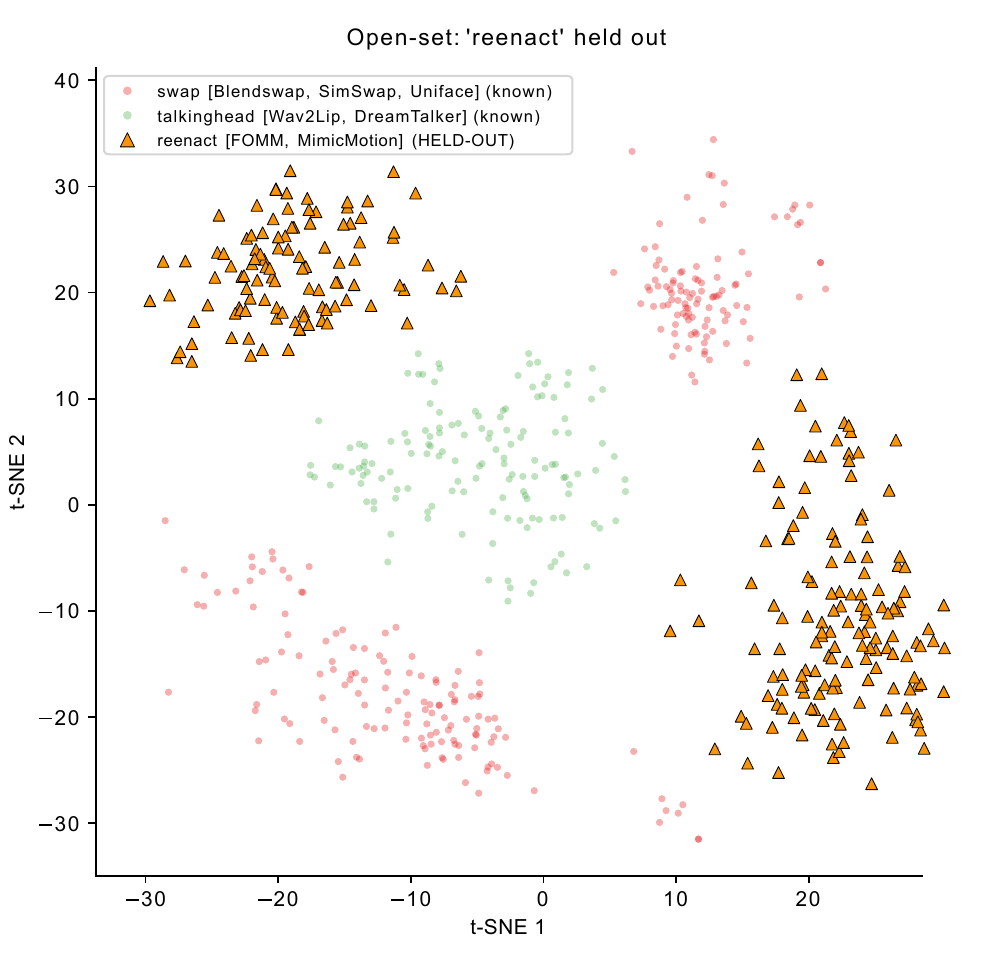} \caption{Reenactment family held out.} \label{fig:openset-reenact} \end{subfigure} \hfill \begin{subfigure}[t]{0.49\textwidth} \centering \includegraphics[width=\linewidth]{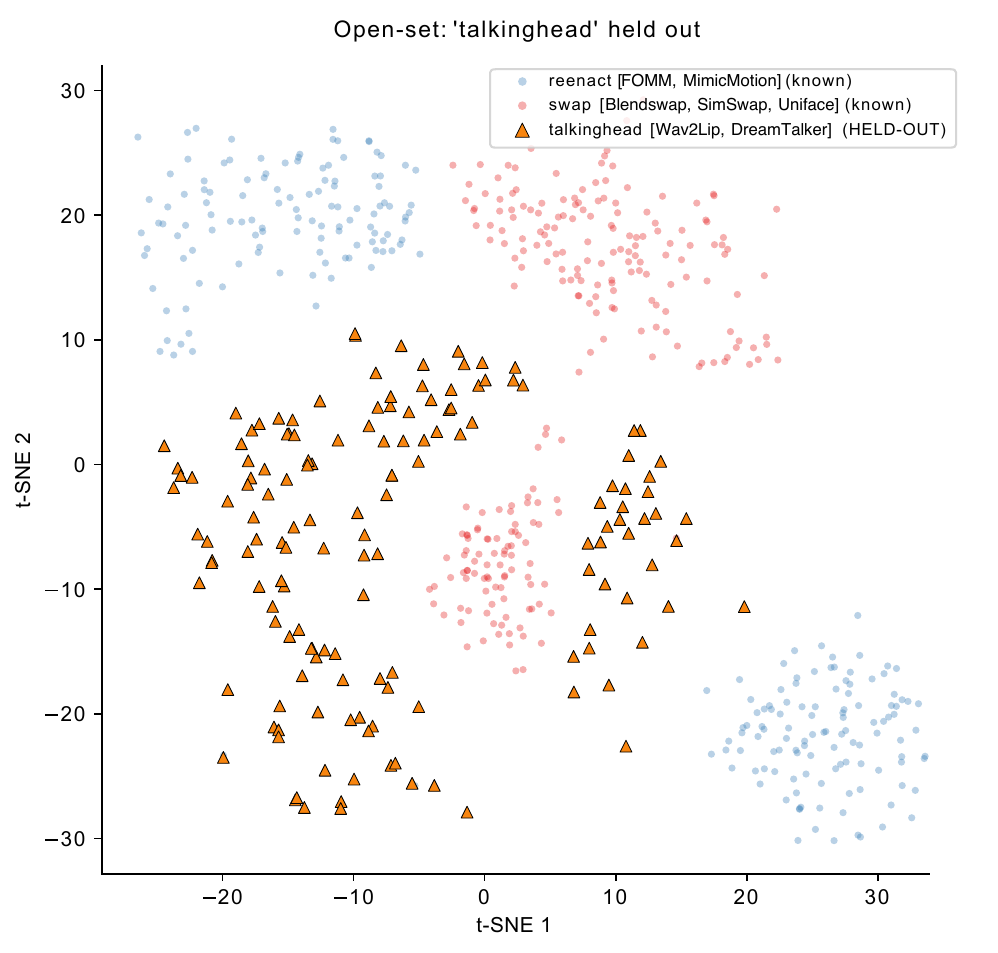} \caption{Talking-head family held out.} \label{fig:openset-talkinghead} \end{subfigure} \caption{ Qualitative visualisation of open-set organisation under family-level holdout. Points show the projected attribution embedding ($z_a^m$). (a) Reenactment is withheld from the initial memory while swap and talking-head families remain known. (b) Talking-head is withheld while reenactment and swap remain known. The plots complement the quantitative open-set results in Table~\ref{tab:openset} by visualising how held-out evidence is organised relative to the known manipulation families. } \label{fig:openset-visualisation} \end{figure*}

Figure~\ref{fig:openset-visualisation} complements the quantitative family-holdout results by visualising the memory embedding when an entire manipulation family is absent from the initial taxonomy. We show two complementary settings, withholding reenactment (Fig.~\ref{fig:openset-reenact}) and talking-head (Fig.~\ref{fig:openset-talkinghead}), while retaining the remaining visual manipulation families as known. These visualisations provide a qualitative view of the behaviour measured quantitatively by OSCR, NMI, and ARI in Table~\ref{tab:openset}. In particular, they allow us to inspect whether evidence from a family excluded during training remains distinguishable from the known-family structure. 

\section{Qualitative Analysis of Unified Audio--Visual Forensics} \label{sec:supp-qualitative}
We provide qualitative examples taken from the DDL dataset spanning the four combinations of audio and visual authenticity: both modalities manipulated, manipulated visual with authentic audio, authentic visual with manipulated audio, and both modalities authentic. For each clip, the visualisation reports the clip-level authenticity prediction, modality-specific temporal localisation, segment-level spatial evidence, manipulation-family and generator predictions, and retrieved reference examples. Together, these cases illustrate how the different forensic outputs produced by the framework relate to the same input, rather than evaluating each task through a separate task-specific pipeline.

\subsection{Audio--Visual Manipulation} 
\begin{figure*}[t] \centering \begin{subfigure}[t]{\textwidth} \centering \includegraphics[width=\linewidth]{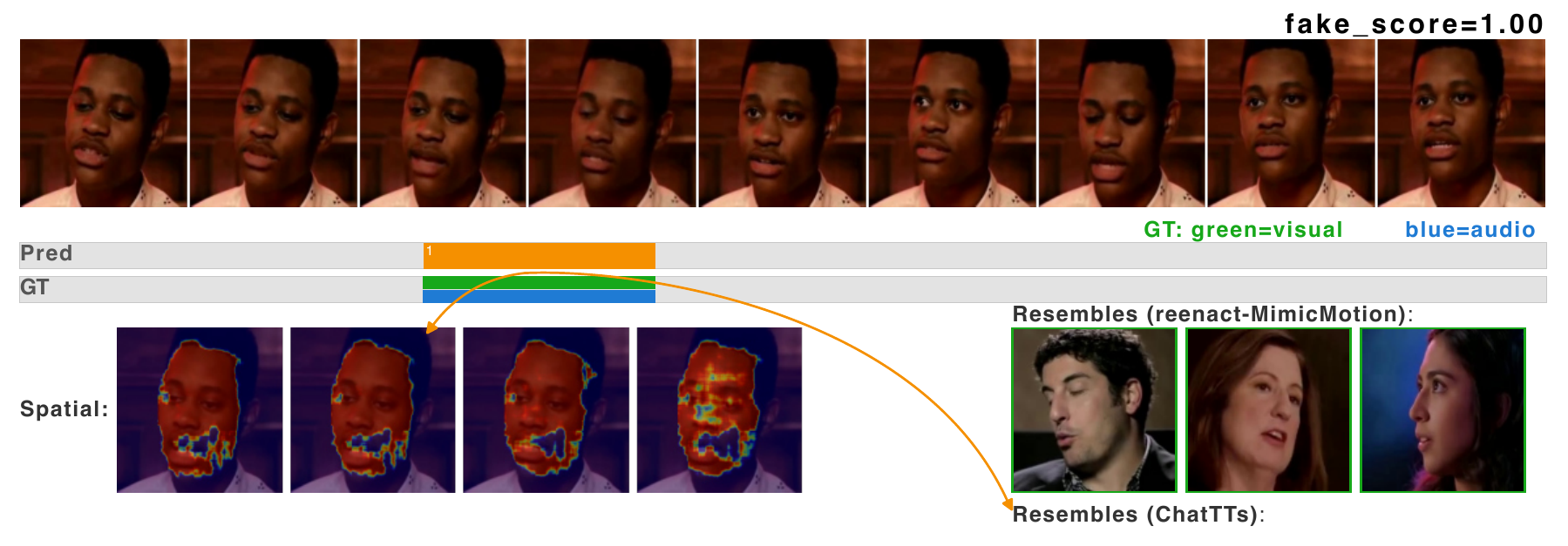} \caption{} \end{subfigure} \hfill \begin{subfigure}[t]{\textwidth} \centering \includegraphics[width=\linewidth]{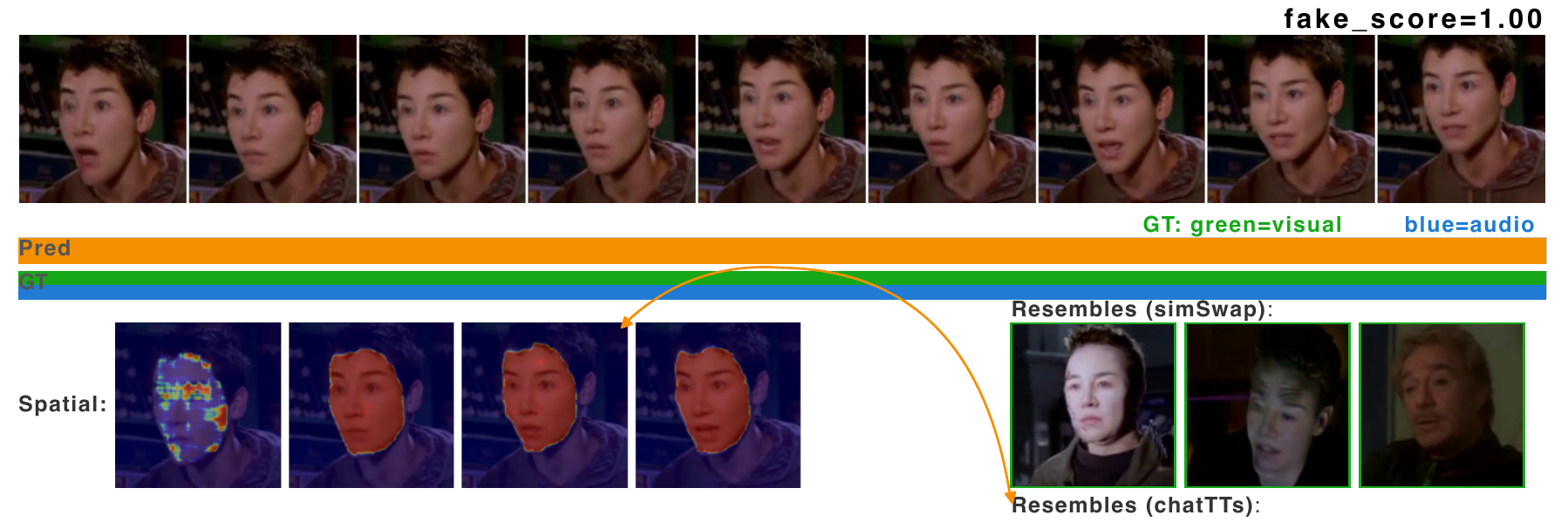} \caption{} \end{subfigure} \hfill \begin{subfigure}[t]{\textwidth} \centering \includegraphics[width=\linewidth]{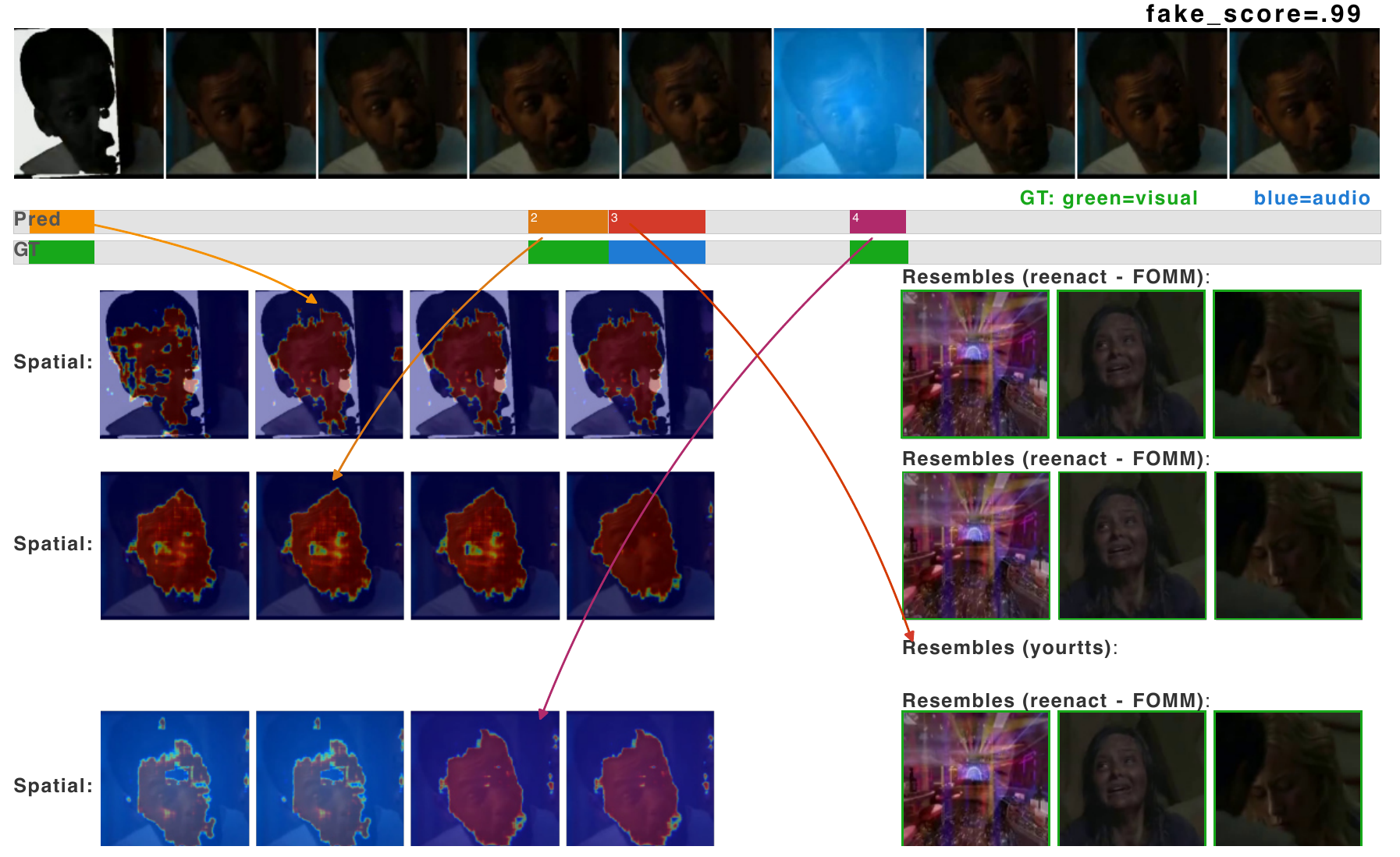} \caption{} \end{subfigure} \caption{\textbf{Qualitative results for joint visual and audio manipulations.} Three examples show linked clip-level detection, modality-specific temporal localisation, spatial evidence, and source attribution within a single forensic pipeline.} \label{fig:qual-avfake}
\end{figure*}

Figure~\ref{fig:qual-avfake} shows examples in which both visual and audio modalities are manipulated. The framework identifies the clips as fake while simultaneously localising the manipulated evidence in time and space and providing source-level predictions. Importantly, the temporal output is modality-specific: visual and audio evidence need not occupy identical temporal support, while the spatial output further localises the visual evidence within the predicted segment. These examples therefore illustrate the intended decomposition of a single clip-level decision into complementary temporal, spatial, and attribution evidence.

\subsection{Visual Manipulation with Authentic Audio} 
\begin{figure*}[t] \centering \begin{subfigure}[t]{\textwidth} \centering \includegraphics[width=\linewidth]{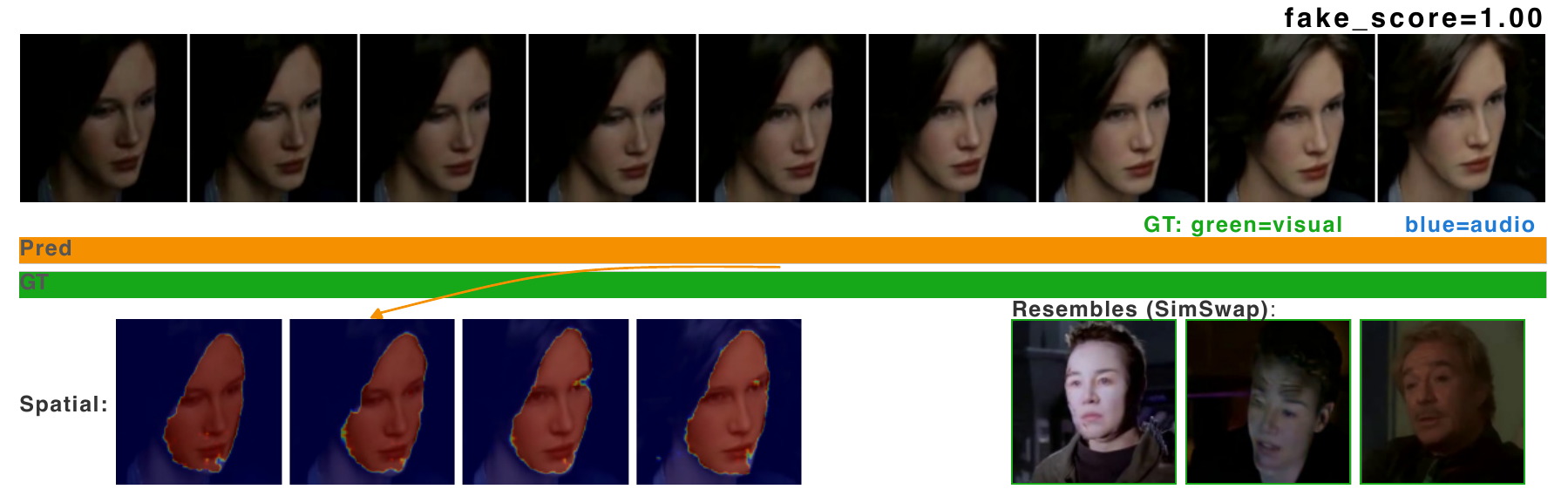} \caption{} \end{subfigure} \hfill \begin{subfigure}[t]{\textwidth} \centering \includegraphics[width=\linewidth]{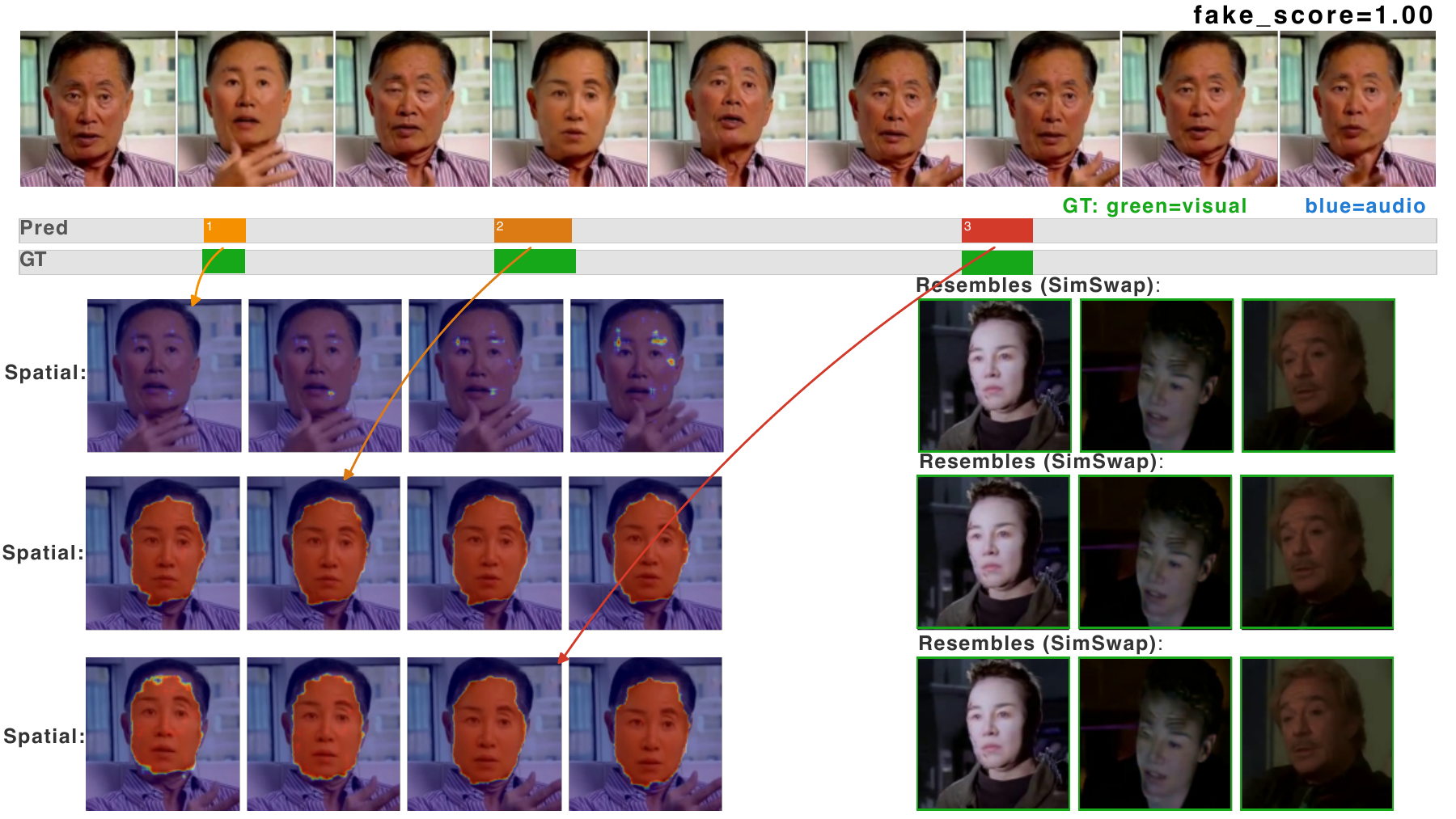} \caption{} \end{subfigure} \hfill \begin{subfigure}[t]{\textwidth} \centering \includegraphics[width=\linewidth]{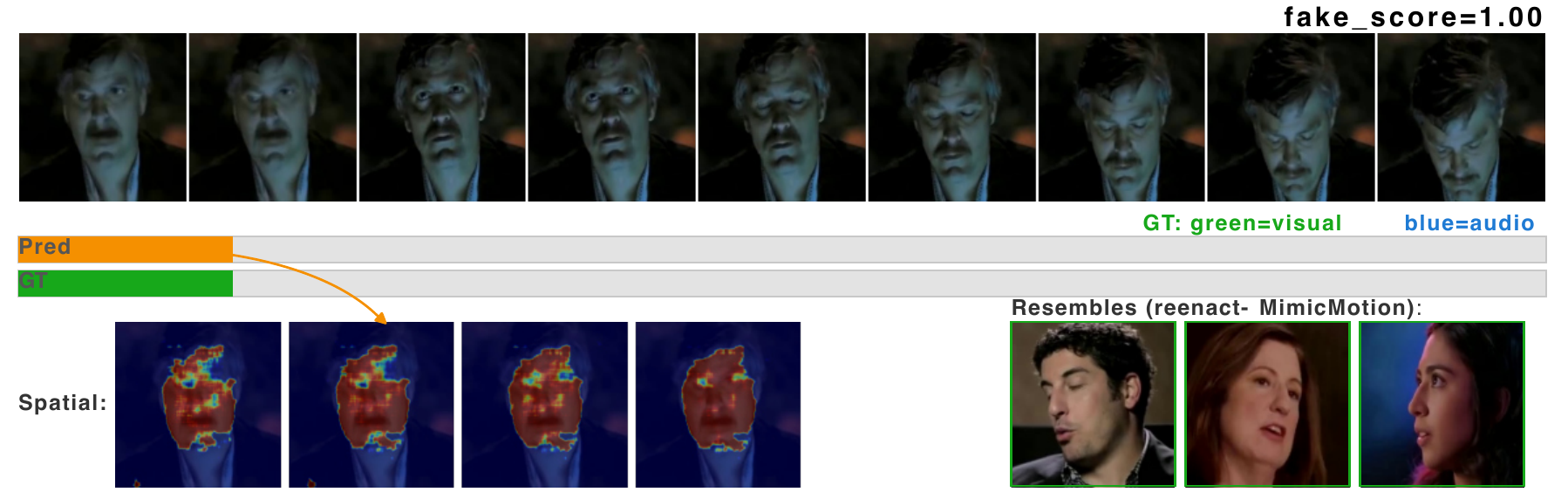} \caption{} \end{subfigure} \caption{\textbf{Qualitative results for visual manipulations with authentic audio.} The unified pipeline links temporal and spatial localisation of visual evidence with manipulation-family and generator attribution, without requiring corresponding audio manipulation.} \label{fig:qual-vfake}
\end{figure*}

Figure~\ref{fig:qual-vfake} considers the complementary case in which the manipulation is confined to the visual modality while the audio is authentic. The examples show that the framework can identify and temporally localise visual manipulation without requiring concurrent audio manipulation signatures. Within the detected intervals, the spatial reader further identifies the image regions responsible for the visual prediction, while the attribution pathway provides manipulation-family and generator evidence. This separation is important for multimodal forensics: the absence of manipulated evidence in one modality should not suppress evidence present in the other.

\subsection{Audio Manipulation with Authentic Visual Content} 
\begin{figure*}[t] \centering \begin{subfigure}[t]{\textwidth} \centering \includegraphics[width=\linewidth]{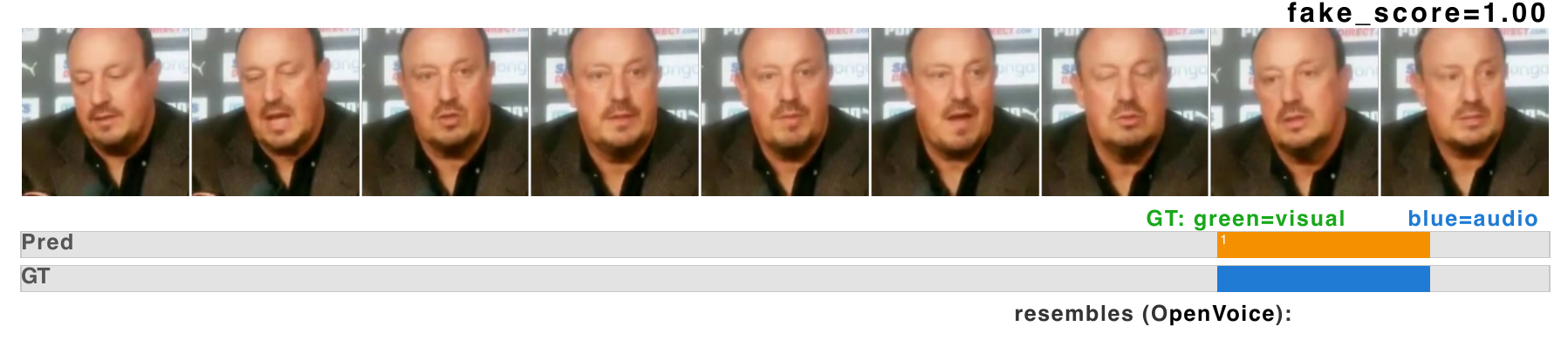} \caption{} \end{subfigure} \hfill \begin{subfigure}[t]{\textwidth} \centering \includegraphics[width=\linewidth]{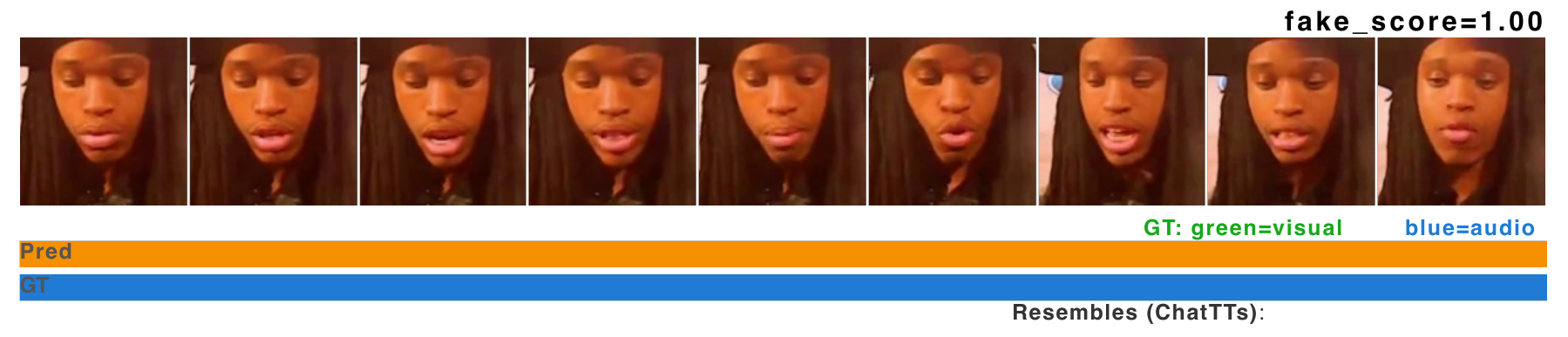} \caption{} \end{subfigure} \hfill 
\begin{subfigure}[t]{\textwidth} \centering \includegraphics[width=\linewidth]{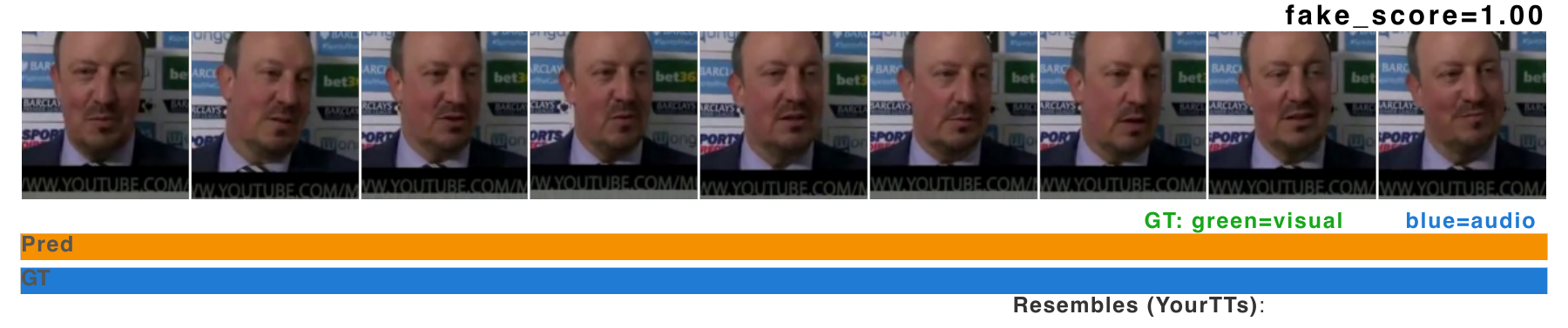} \caption{} \end{subfigure} 

\caption{\textbf{Qualitative results for audio manipulations with authentic visual content.} The unified pipeline detects manipulated clips and temporally localises the audio evidence without requiring an accompanying visual manipulation. These examples demonstrate modality-specific forensic reasoning for heterogeneous multimodal forgeries in which only the audio stream has been altered.} \label{fig:qual-afake}
\end{figure*}

Figure~\ref{fig:qual-afake} reverses the previous condition: visual content remains authentic while manipulation occurs in the audio modality. The clips are nevertheless detected as fake, with the manipulated evidence localised temporally through the audio pathway. 

\subsection{Authentic Audio--Visual Content} 
\begin{figure*}[t] \centering \begin{subfigure}[t]{\textwidth} \centering \includegraphics[width=\linewidth]{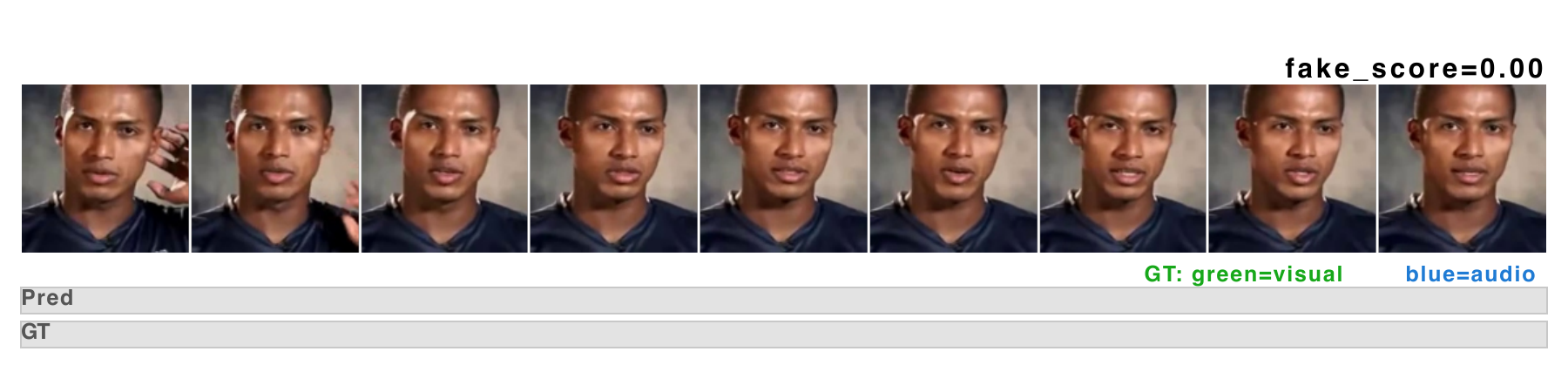} \caption{} \end{subfigure} \hfill \begin{subfigure}[t]{\textwidth} \centering \includegraphics[width=\linewidth]{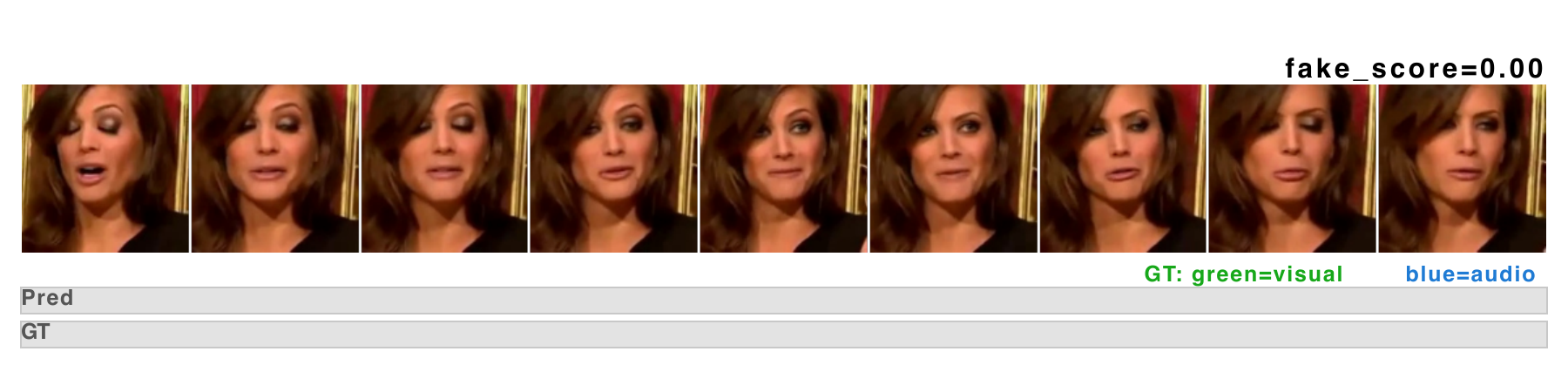} \caption{} \end{subfigure} \hfill 
\begin{subfigure}[t]{\textwidth} \centering \includegraphics[width=\linewidth]{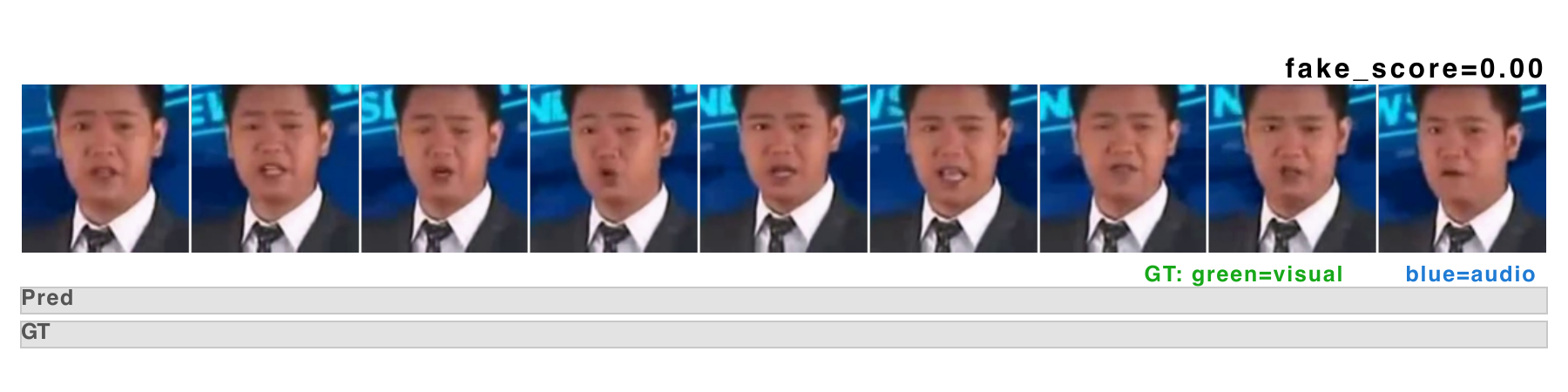} \caption{} \end{subfigure} 
\caption{\textbf{Qualitative results for authentic audio--visual clips.} Fully authentic examples provide a negative control for the manipulated cases above. The unified pipeline produces neither a positive manipulation decision nor spurious localisation evidence when both modalities are authentic.} \label{fig:qual-real}
\end{figure*}

Finally, Fig.~\ref{fig:qual-real} shows clips in which both modalities are authentic. All three examples receive a fake score of $0.00$ and no manipulation intervals are produced. These cases provide an important counterpart to the manipulated examples above. The richer forensic outputs remain conditional on detected manipulation evidence rather than being produced indiscriminately for every input.

\subsection{Discussion} \label{sec:supp-qualitative-discussion} Taken together, these examples highlight an important distinction between the proposed framework and a collection of independently trained forensic tools. A single input is analysed through one pipeline, yet the resulting evidence answers several complementary questions: whether the clip is manipulated, which modality contains the evidence, when that evidence occurs, where visual manipulation is located, and what manipulation family or generator best explains it. The outputs are therefore linked views of the same forensic evidence rather than predictions obtained by running separate detection, localisation, and attribution systems. The four authenticity combinations make this behaviour particularly clear. When both modalities are manipulated, the framework can expose their respective temporal evidence while spatially refining the visual prediction. When only one modality is manipulated, evidence from that modality can support the forensic decision without requiring a corresponding manipulation in the other. Conversely, fully authentic examples produce neither a positive clip-level decision nor spurious localisation intervals. This is important in practical multimodal forensics, where manipulation may affect one modality, both modalities, or only a short portion of either stream. More broadly, the qualitative results illustrate the role of the paper's complementary representations. Detection and localisation benefit from an adaptive hierarchical memory whose known-family evidence evolves through forensic-aware refinement, whereas generator attribution compares memory-conditioned evidence against fixed source-specific references; unfamiliar deployment evidence is handled separately through open-world family discovery. The same frozen audio--visual feature space also supports the patch-level spatial reader. This separation allows the framework to share evidence where the forensic tasks are compatible without forcing localisation, discovery, and attribution to rely on an identical representation. The significance is therefore not simply that the framework performs multiple forensic tasks. Rather, it provides a coherent forensic analysis of a multimodal input within a single architecture: detection establishes whether manipulation is present, temporal and spatial localisation identify its support, attribution characterises its likely source, and the hierarchical memory provides a mechanism for organising evidence that does not fit the known taxonomy. The quantitative results in the main paper evaluate these capabilities individually; the examples here show how they come together for the same input.

\section{Limitations and Future Work} \label{sec:limitations}
 Our framework links attribution and open-set discovery to localised memory evidence. Attribution depends on both the predicted manipulation support and the corresponding memory readout, while discovery depends on evidence identified by the temporal localiser. Errors in localisation or retrieval can therefore propagate to these downstream outputs. Similarly, frozen CLIP and XLS-R features provide a stable, reusable feature space, but may miss manipulation cues captured by stronger or partially adapted encoders. 
 
 Our open-set results show that memory can route unseen generators to known families and form new families without labels. Evaluation on larger generator pools, additional held-out families, and longer deployment streams, including adaptive discovery thresholds, would better characterise discovery at scale. 
 
 FOCAL provides a controlled protocol for examining the evidence on which detection relies. Its construction pipeline and matched controls are generator-agnostic, allowing expansion to additional editing and voice-cloning models as they emerge.

\section{Related Work}
\subsection{Deepfake Detection and Localization}
\label{subsec:rw_detloc}
Early face forgery detectors largely framed the problem as whole-image or whole-video classification \cite{rossler2019faceforensics++, dang2020detection}, treating forensic analysis as a binary real versus fake decision. As benchmarks such as ForgeryNet \cite{he2021forgerynet} introduced richer spatial and temporal annotations, attention shifted towards localisation. Temporal localisation methods, including BA-TFD+ \cite{cai2023glitch} and UMMAFormer \cite{zhang2023ummaformer}, identify manipulated segments using temporal and multimodal cues, while spatial localisation approaches seek pixel-level evidence of tampering. Representative examples include TruFor \cite{guillaro2023trufor}, which combines visual content and noise fingerprints to estimate integrity and localisation maps, and DeCLIP \cite{smeu2025declip}, which decodes frozen CLIP features with a convolutional decoder to produce dense manipulation maps that generalise across unseen generators. We adopt the frozen-CLIP decoding principle for our spatial branch, while additionally conditioning patch-level evidence on the retrieved memory readout. More recent work has begun exploring explainable multimodal forensics, weakly supervised localisation, and model attribution \cite{xu2025multimodal, feng2026explainable, jia2022model, ahmad2025fame}, and omniFD \cite{liu2025omnifd} takes a further step, unifying forgery detection and spatio-temporal localisation across images and videos through a shared multi-task encoder. Nonetheless, these efforts still treat forensic tasks in a largely fragmented manner: attribution in particular remains separate from localisation, and no single representation links a decision to the evidence and source that explain it. We instead pursue a shared forensic evidence space that supports detection, spatial localisation, temporal localisation, and attribution within one memory-guided architecture. This differs from omniFD in both scope and mechanism: we treat attribution as a first-class task linked to the same localised forensic evidence, and we unify through a memory that supports open-world discovery rather than a fixed shared-parameter encoder.

\subsection{Memory and Prototype Learning for Deepfake Analysis}
\label{subsec:rw_memory}
A binary detector can fit the artefacts of its training generators without ever
forming an explicit picture of what different manipulations look like. Storing
embeddings, exemplars, or prototypes changes this: the detector can compare a
query against previously observed evidence rather than rely on a purely
parametric decision. The literature has pursued this idea in largely separate
directions, and it is the separation, more than any single limitation, that
motivates our design.

\noindent\textbf{Neural memory for generalisation:}
Fernando et al.\ propose one of the earliest neural-memory detectors, storing
face embeddings and local patches in a bounded FIFO buffer and retrieving them
through patch- and image-level attention \cite{fernando2020detection}. The
useful distinction here is between dynamic \emph{access} and growing
\emph{knowledge}. The buffer changes as inputs arrive, but its capacity is fixed, 
and old entries are simply discarded; nothing creates a lasting, source-specific
representation when an unfamiliar forgery appears. The resulting system behaves more like a short-term working memory than a persistent forensic knowledge base, and its output remains a binary real-versus-fake decision.

\noindent\textbf{Prototypes for interpretable detection:}
Prototype methods constrain decisions to be read through representative
references. DPNet grounds spatio-temporal prototypes to training patches and
exposes which regions triggered a decision \cite{trinh2021interpretable}, but
its ``dynamic'' prototypes are input-dependent activations, not a store that
grows after training: the set is fixed and predetermined. Related work adds
expert-driven prototype curation \cite{bouter2024protoexplorer}, heatmap-based
explanation \cite{khalid2023dfp, khalid2024explanet}, and fast novelty rejection
by density-peak prototypes \cite{pellicer2024pudd}. These improve transparency,
yet refinement is offline or requires retraining, the references stay tied to
the training distribution, and the end product remains a single visual decision.

\noindent\textbf{Exemplar banks and prototype attribution:}
A parallel line stores references in a frozen feature space. CLIP-based real/fake
banks generalise well to unseen generators \cite{ojha2023towards}, and episodic
prototypical training separates bona fide from spoofed speech
\cite{pal2022synthetic}, but both reduce to one score, and neither localises the source. Attribution-focused prototype methods address this limitation more directly. Generator centroids \cite{fang2023open}, Siamese verification against reference images \cite{abady2024siamese}, and multi-prototype density models \cite{giusti2026proto} all identify known generators and reject unknown ones. They reject, however, rather than \emph{learn} the new generator, and they operate on whole images without spatial or temporal evidence.

\noindent\textbf{Continual and incremental prototypes:}
Continual detectors keep replay sets or distribution surrogates to resist
forgetting across a sequence of forgery domains \cite{pan2023dfil,
sun2025continual, cheng2025stacking}, and recent variants expand prototypes for
new patterns, some hierarchically \cite{tian2024dynamic, liu2025growing}, or
synthesise replay to bound storage \cite{shen2025generative}. These are genuine
exceptions to a static view of memory, but the update happens between training
stages; at inference the model and its memory are fixed again, and the output is
still binary detection rather than attribution or localisation.

\noindent\textbf{Towards open-world, localised memory:}
The closest work begins to join growth with discovery. Clustering-based
discovery adds novel-class prototypes during semi-supervised training
\cite{liu2025data}, hierarchical anchors support incremental attribution
\cite{qin2026increfa}, and streaming promotion of rejected-sample clusters
performs true incremental discovery of new attribution categories
\cite{infantino2026face}. Each remains image-only and, in most cases, grows only
within a controlled adaptation phase. Prototype-guided localisation
\cite{li2025bi, li2026prototype} and memory-anchored multimodal reasoning
\cite{chen2025memory} supply the missing region- and modality-level evidence,
but through static retrieval banks that neither attribute at the generator level
nor grow on their own.

The ingredients therefore exist, but in different systems: memory for
generalisation, prototypes for interpretation, replay for continual learning,
centroids for attribution, and static banks for localisation. To our knowledge,
none brings deployment-time category growth together with authenticity
detection, generator attribution, and spatial-temporal localisation within a unified memory-guided architecture. We pursue exactly that. The point is not to hold more prototypes, but to give the store persistent semantics and explicit update policies: known-family evidence is refined according to forensic consistency, while unfamiliar deployment evidence may form new categories without retraining the detector.

\subsection{Deepfake Datasets and Benchmarks for Localization} \label{subsec:rw_dataset} 

Recent benchmarks have moved deepfake analysis beyond whole-video authenticity classification towards spatially, temporally, and multimodally grounded forensic reasoning. ForgeryNet provides large-scale face-forgery data with image-level masks and temporal segment annotations spanning diverse manipulation methods and perturbations \cite{he2021forgerynet}. LAV-DF introduces content-driven audio, visual, and audio-visual manipulations embedded within authentic videos, together with aligned temporal annotations for localised analysis \cite{cai2023glitch}. AV-Deepfake1M extends this setting to more than one million clips and over 2,000 subjects, while AV-Deepfake1M++ further increases scale and introduces broader real-world perturbations \cite{cai2024av, cai2025av}. DDL broadens coverage further, spanning 80 forgery methods, multiple scenarios and modalities, and providing over one million spatial masks and hundreds of thousands of temporal segments \cite{miao2025ddl}. Collectively, these datasets have shifted evaluation from detecting whether a forgery exists towards identifying where and when manipulation occurs. 

Audio benchmarks address a closely related challenge. PartialSpoof and Half-Truth embed synthetic speech segments or manipulated words within otherwise authentic utterances, enabling sub-utterance localisation rather than clip-level spoof detection \cite{zhang2022partialspoof, yi2021half}. ADD 2023 extends this setting to manipulated-interval localisation and deepfake-algorithm recognition \cite{yi2023add}, while ASVspoof 5 increases diversity across speakers, environments, attacks, and adversarial conditions \cite{wang2026asvspoof}. Together, these resources have established increasingly realistic testbeds for fine-grained temporal analysis in both audio and video domains. 

Yet richer annotations alone do not guarantee that a model learns the intended forensic evidence. Detectors may achieve strong performance by exploiting artefacts unrelated to the manipulation itself. For example, simple splicing traces have been shown to reveal PartialSpoof and Half-Truth samples without learning synthesis cues \cite{negroni2024analyzing}, while transcription-only models can exploit semantic inconsistencies in partial audio-visual datasets \cite{pimentel2026partial}. This highlights a broader limitation of existing benchmarks: they evaluate localisation accuracy, but provide limited insight into what evidence produced that localisation. A further limitation is where the manipulation is allowed to occur. In
localisation benchmarks, the edited evidence is concentrated in the face or in
the speech signal, so a detector can succeed by attending to a small,
predictable part of the scene. Our benchmark deliberately moves manipulation away from these regions. The visual subset introduces small, semantically plausible
edits placed anywhere in the frame and lasting only a few seconds, such as a
bird added to the background sky or a gold chain that was
not originally present, so that the manipulated support is often small, off-face,
and easily missed by face-centric detectors. The audio-visual subset instead
alters meaning rather than appearance: authentic footage is spliced and
recomposed, or single words are replaced with cloned speech so that the
narrative of an otherwise genuine clip is inverted while leaving few local
synthesis traces. These manipulations exercise spatial, temporal, and narrative
evidence that face- and voice-centred datasets rarely probe. Our benchmark further introduces matched control conditions that disentangle synthesis artefacts, Digital Signal Processing artefacts, and manipulated content while retaining fine-grained spatial and temporal annotations. The goal is therefore not only to measure whether a model localises the correct region or interval, but also whether its predictions are grounded in the intended forensic evidence.

\end{document}